\pdfoutput=1
\documentclass[11pt]{article}
\PassOptionsToPackage{hyphens}{url}
\usepackage[preprint]{acl}
\usepackage{times}
\usepackage{latexsym}
\usepackage[T1]{fontenc}
\usepackage[utf8]{inputenc}
\usepackage{microtype}
\usepackage{graphicx}
\usepackage{amsmath,amssymb}
\newtheorem{proposition}{Proposition}
\usepackage{booktabs}
\usepackage{array}
\usepackage{xcolor}
\newcommand{\chg}[1]{#1}
\ifdefined\pdfinfoomitdate \pdfinfoomitdate=1 \pdftrailerid{}\fi
\definecolor{oiBlue}{HTML}{0072B2}\definecolor{oiOrange}{HTML}{E69F00}\definecolor{oiGreen}{HTML}{009E73}
\definecolor{oiVerm}{HTML}{D55E00}\definecolor{oiSky}{HTML}{56B4E9}

\newcommand{\erPrivR}{$-$5.2}
\newcommand{\erPrivRLo}{$-$6.1}
\newcommand{\erPrivRHi}{$-$4.2}
\newcommand{\erPrivRsem}{$-$7.6}

\newcommand{\erPrivRsnd}{$-$2.8}

\newcommand{\erPrivG}{+12.3}

\newcommand{\erPrivP}{$-$15.9}
\newcommand{\erPrivProm}{$-$22.2}
\newcommand{\erShEightR}{$-$6.5}
\newcommand{\erShEightRLo}{$-$7.8}
\newcommand{\erShEightRHi}{$-$5.3}
\newcommand{\erShEightRsem}{$-$8.4}

\newcommand{\erShEightRsnd}{$-$4.6}

\newcommand{\erShEightG}{+12.2}

\newcommand{\erShEightP}{$-$13.6}
\newcommand{\erShEightProm}{$-$19.3}
\newcommand{\erShTwentyfourR}{$-$8.5}
\newcommand{\erShTwentyfourRLo}{$-$9.6}
\newcommand{\erShTwentyfourRHi}{$-$7.5}
\newcommand{\erShTwentyfourRsem}{$-$12.4}

\newcommand{\erShTwentyfourRsnd}{$-$4.6}

\newcommand{\erShTwentyfourG}{+12.3}

\newcommand{\erShTwentyfourP}{$-$18.9}
\newcommand{\erShTwentyfourProm}{$-$22.8}

\newcommand{\erDiffPrivShTwentyfourR}{+3.3}
\newcommand{\erDiffPrivShTwentyfourRLo}{2.4}
\newcommand{\erDiffPrivShTwentyfourRHi}{4.3}

\newcommand{\deltaR}{2.52}
\newcommand{\erPrivAdevSnd}{$-$0.1}
\newcommand{\erPrivAdevSndLo}{$-$0.2}
\newcommand{\erPrivAdevSndHi}{0.1}
\newcommand{\rpP}{+1.1}
\newcommand{\rpPLo}{$-$1.3}
\newcommand{\rpPHi}{3.6}

\newcommand{\rpPhel}{+0.8}

\newcommand{\rpR}{+1.5}
\newcommand{\rpRLo}{0.8}
\newcommand{\rpRHi}{2.3}
\newcommand{\rpRsem}{+2.1}

\newcommand{\rpRsnd}{+1.0}

\newcommand{\rpG}{+12.0}

\newcommand{\rcDiffP}{$-$0.9}
\newcommand{\rcDiffPLo}{$-$3.3}
\newcommand{\rcDiffPHi}{1.6}
\newcommand{\rcDiffR}{$-$1.0}
\newcommand{\rcDiffRLo}{$-$1.9}
\newcommand{\rcDiffRHi}{$-$0.2}
\newcommand{\rcNatVsRandomP}{$-$0.2}
\newcommand{\rcNatVsRandomPLo}{$-$1.8}
\newcommand{\rcNatVsRandomPHi}{1.5}
\newcommand{\rcNatVsRandomR}{$-$0.4}
\newcommand{\rcNatVsRandomRLo}{$-$1.3}
\newcommand{\rcNatVsRandomRHi}{0.6}
\newcommand{\grN}{28}
\newcommand{\grNall}{34}
\newcommand{\grMedPct}{94}

\newcommand{\grPriorMedPct}{$-$1}

\newcommand{\grAllLost}{296}
\newcommand{\grAllRec}{266}
\newcommand{\grAllRecPct}{90}
\newcommand{\grAllPrior}{$-$28}

\newcommand{\pmDiffR}{$-$2.0}
\newcommand{\pmDiffRLo}{$-$3.6}
\newcommand{\pmDiffRHi}{$-$0.4}

\newcommand{\rkFoneNN}{23}

\newcommand{\rkNspaces}{124}

\newcommand{\rkCtrlNN}{98.8}

\newcommand{\auN}{24{,}208}

\newcommand{\paNsets}{284}
\newcommand{\paNssd}{145}
\newcommand{\paNssr}{139}
\newcommand{\paBaseExt}{72.9}
\newcommand{\paBaseSsd}{93.1}
\newcommand{\paBaseSsr}{51.8}
\newcommand{\paDataRepExt}{\chg{+5.2}}
\newcommand{\paDataRepExtLo}{\chg{1.1}}
\newcommand{\paDataRepExtHi}{\chg{9.4}}
\newcommand{\paDataRepSsd}{\chg{$-$1.4}}
\newcommand{\paDataRepSsdLo}{\chg{$-$4.6}}
\newcommand{\paDataRepSsdHi}{\chg{1.5}}
\newcommand{\paDataRepSsr}{\chg{+12.0}}
\newcommand{\paDataRepSsrLo}{\chg{5.0}}
\newcommand{\paDataRepSsrHi}{\chg{19.2}}
\newcommand{\paDataRepPairs}{\chg{+6.2}}
\newcommand{\paDataRepPairsLo}{\chg{1.6}}
\newcommand{\paDataRepPairsHi}{\chg{10.7}}
\newcommand{\paDataRepP}{\chg{+2.8}}
\newcommand{\paDataRepPLo}{\chg{1.5}}
\newcommand{\paDataRepPHi}{\chg{4.3}}
\newcommand{\paDataRepR}{\chg{+0.3}}
\newcommand{\paDataRepRLo}{\chg{$-$0.6}}
\newcommand{\paDataRepRHi}{\chg{1.2}}
\newcommand{\paDataRepG}{\chg{$-$0.3}}
\newcommand{\paDataRepGLo}{\chg{$-$0.9}}
\newcommand{\paDataRepGHi}{\chg{0.1}}
\newcommand{\paDataRepGGsil}{\chg{+3.4}}
\newcommand{\paDataRepGGsilLo}{\chg{0.8}}
\newcommand{\paDataRepGGsilHi}{\chg{6.0}}

\newcommand{\paLossDataExt}{\chg{$-$0.8}}
\newcommand{\paLossDataExtLo}{\chg{$-$5.3}}
\newcommand{\paLossDataExtHi}{\chg{3.9}}
\newcommand{\paLossDataSsd}{\chg{$-$1.8}}
\newcommand{\paLossDataSsdLo}{\chg{$-$5.1}}
\newcommand{\paLossDataSsdHi}{\chg{1.5}}
\newcommand{\paLossDataSsr}{\chg{+0.2}}
\newcommand{\paLossDataSsrLo}{\chg{$-$7.1}}
\newcommand{\paLossDataSsrHi}{\chg{7.9}}
\newcommand{\paLossDataPairs}{\chg{$-$1.3}}
\newcommand{\paLossDataPairsLo}{\chg{$-$5.7}}
\newcommand{\paLossDataPairsHi}{\chg{3.6}}
\newcommand{\paLossDataP}{\chg{$-$0.6}}
\newcommand{\paLossDataPLo}{\chg{$-$2.2}}
\newcommand{\paLossDataPHi}{\chg{1.0}}
\newcommand{\paLossDataR}{\chg{$-$0.2}}
\newcommand{\paLossDataRLo}{\chg{$-$1.1}}
\newcommand{\paLossDataRHi}{\chg{0.8}}

\newcommand{\paLossShufExt}{\chg{+1.1}}
\newcommand{\paLossShufExtLo}{\chg{$-$2.5}}
\newcommand{\paLossShufExtHi}{\chg{5.0}}
\newcommand{\paLossShufSsd}{\chg{$-$0.9}}
\newcommand{\paLossShufSsdLo}{\chg{$-$3.8}}
\newcommand{\paLossShufSsdHi}{\chg{1.7}}
\newcommand{\paLossShufSsr}{\chg{+3.1}}
\newcommand{\paLossShufSsrLo}{\chg{$-$2.9}}
\newcommand{\paLossShufSsrHi}{\chg{10.0}}
\newcommand{\paLossShufPairs}{\chg{+0.8}}
\newcommand{\paLossShufPairsLo}{\chg{$-$3.2}}
\newcommand{\paLossShufPairsHi}{\chg{5.1}}
\newcommand{\paLossShufP}{\chg{+0.1}}

\newcommand{\paLossShufR}{\chg{$-$0.4}}

\newcommand{\paLossRepExt}{\chg{+4.3}}
\newcommand{\paLossRepExtLo}{\chg{$-$0.4}}
\newcommand{\paLossRepExtHi}{\chg{8.9}}
\newcommand{\paLossRepSsd}{\chg{$-$3.2}}
\newcommand{\paLossRepSsdLo}{\chg{$-$6.9}}
\newcommand{\paLossRepSsdHi}{\chg{$-$0.2}}
\newcommand{\paLossRepSsr}{\chg{+12.2}}
\newcommand{\paLossRepSsrLo}{\chg{4.4}}
\newcommand{\paLossRepSsrHi}{\chg{20.3}}
\newcommand{\paLossRepPairs}{\chg{+4.9}}
\newcommand{\paLossRepPairsLo}{\chg{0.8}}
\newcommand{\paLossRepPairsHi}{\chg{9.1}}
\newcommand{\paLossRepP}{\chg{+2.3}}

\newcommand{\paLossRepR}{\chg{+0.1}}

\newcommand{\paDataRepSeedsPos}{\chg{3}}
\newcommand{\paDataRepExtSA}{\chg{+7.7}}

\newcommand{\paDataRepExtSB}{\chg{+4.6}}

\newcommand{\paDataRepExtSC}{\chg{+3.2}}

\newcommand{\paSixExt}{\chg{+5.2}}
\newcommand{\paSixExtLo}{\chg{1.9}}
\newcommand{\paSixExtHi}{\chg{8.5}}
\newcommand{\paSixPairs}{\chg{+5.3}}
\newcommand{\paSixPairsLo}{\chg{1.8}}
\newcommand{\paSixPairsHi}{\chg{8.8}}
\newcommand{\paSixP}{\chg{+2.6}}
\newcommand{\paSixPLo}{\chg{1.4}}
\newcommand{\paSixPHi}{\chg{3.7}}
\newcommand{\paSixR}{\chg{+0.3}}
\newcommand{\paSixRLo}{\chg{$-$0.3}}
\newcommand{\paSixRHi}{\chg{0.8}}
\newcommand{\paSixG}{\chg{$-$0.3}}
\newcommand{\paSixGLo}{\chg{$-$0.6}}
\newcommand{\paSixGHi}{\chg{0.1}}
\newcommand{\paSixExtTLo}{\chg{3.6}}
\newcommand{\paSixExtTHi}{\chg{6.8}}
\newcommand{\paSixPairsTLo}{\chg{3.1}}
\newcommand{\paSixPairsTHi}{\chg{7.5}}
\newcommand{\paSixSeedsPos}{\chg{6}}
\newcommand{\paNnat}{253}
\newcommand{\paNsyn}{31}
\newcommand{\paArmRepExt}{+1.2}
\newcommand{\paArmRepExtLo}{$-$2.8}
\newcommand{\paArmRepExtHi}{5.2}
\newcommand{\paArmRepPairs}{+2.1}
\newcommand{\paArmRepPairsLo}{$-$1.7}
\newcommand{\paArmRepPairsHi}{5.9}
\newcommand{\paArmRepSsd}{+0.2}
\newcommand{\paArmRepSsdLo}{$-$3.3}
\newcommand{\paArmRepSsdHi}{3.6}
\newcommand{\paArmRepSsr}{+2.2}
\newcommand{\paArmRepSsrLo}{$-$5.0}
\newcommand{\paArmRepSsrHi}{9.3}
\newcommand{\paArmRepP}{+2.6}

\newcommand{\paArmRepR}{+0.1}

\newcommand{\paArmCeExt}{\chg{+6.3}}
\newcommand{\paArmCeExtLo}{\chg{0.8}}
\newcommand{\paArmCeExtHi}{\chg{11.7}}
\newcommand{\paArmCePairs}{\chg{+8.3}}
\newcommand{\paArmCePairsLo}{\chg{2.5}}
\newcommand{\paArmCePairsHi}{\chg{13.8}}
\newcommand{\paArmCeSsd}{\chg{$-$1.1}}
\newcommand{\paArmCeSsdLo}{\chg{$-$5.6}}
\newcommand{\paArmCeSsdHi}{\chg{3.1}}
\newcommand{\paArmCeSsr}{\chg{+14.1}}
\newcommand{\paArmCeSsrLo}{\chg{4.5}}
\newcommand{\paArmCeSsrHi}{\chg{23.5}}
\newcommand{\paArmCeP}{\chg{+5.5}}

\newcommand{\paArmCeR}{\chg{+0.4}}

\newcommand{\paArmSetExt}{\chg{+5.5}}
\newcommand{\paArmSetExtLo}{\chg{0.5}}
\newcommand{\paArmSetExtHi}{\chg{10.7}}
\newcommand{\paArmSetPairs}{\chg{+7.0}}
\newcommand{\paArmSetPairsLo}{\chg{2.0}}
\newcommand{\paArmSetPairsHi}{\chg{12.3}}
\newcommand{\paArmSetSsd}{\chg{$-$3.0}}
\newcommand{\paArmSetSsdLo}{\chg{$-$7.2}}
\newcommand{\paArmSetSsdHi}{\chg{1.1}}
\newcommand{\paArmSetSsr}{\chg{+14.4}}
\newcommand{\paArmSetSsrLo}{\chg{5.3}}
\newcommand{\paArmSetSsrHi}{\chg{23.5}}
\newcommand{\paArmSetP}{\chg{+4.9}}

\newcommand{\paArmSetR}{\chg{+0.2}}

\newcommand{\paArmShufExt}{\chg{+4.5}}
\newcommand{\paArmShufExtLo}{\chg{$-$0.7}}
\newcommand{\paArmShufExtHi}{\chg{9.4}}
\newcommand{\paArmShufPairs}{\chg{+6.2}}
\newcommand{\paArmShufPairsLo}{\chg{1.1}}
\newcommand{\paArmShufPairsHi}{\chg{11.2}}
\newcommand{\paArmShufSsd}{\chg{$-$2.1}}
\newcommand{\paArmShufSsdLo}{\chg{$-$5.9}}
\newcommand{\paArmShufSsdHi}{\chg{1.4}}
\newcommand{\paArmShufSsr}{\chg{+11.3}}
\newcommand{\paArmShufSsrLo}{\chg{2.1}}
\newcommand{\paArmShufSsrHi}{\chg{20.2}}
\newcommand{\paArmShufP}{\chg{+4.8}}

\newcommand{\paArmShufR}{\chg{+0.6}}

\newcommand{\qrExt}{+5.4}
\newcommand{\qrExtLo}{1.8}
\newcommand{\qrExtHi}{9.2}

\newcommand{\qrPairs}{+7.1}
\newcommand{\qrPairsLo}{3.6}
\newcommand{\qrPairsHi}{10.9}
\newcommand{\qrP}{+2.0}
\newcommand{\qrPLo}{0.4}
\newcommand{\qrPHi}{3.6}
\newcommand{\qrR}{+0.3}

\newcommand{\qrG}{$-$0.2}

\newcommand{\qrExtTLo}{3.2}
\newcommand{\qrExtTHi}{7.6}

\newcommand{\qrAvailable}{1}
\newcommand{\qoExt}{+1.5}
\newcommand{\qoExtLo}{$-$1.1}
\newcommand{\qoExtHi}{4.1}
\newcommand{\qoSsr}{+4.6}
\newcommand{\qoSsrLo}{0.0}
\newcommand{\qoSsrHi}{9.2}

\newcommand{\qoPairs}{+1.2}
\newcommand{\qoPairsLo}{$-$1.6}
\newcommand{\qoPairsHi}{4.0}

\newcommand{\qoR}{+0.2}

\newcommand{\qoG}{+0.1}

\newcommand{\qoBaseSsd}{98.6}
\newcommand{\qoBaseSsr}{70.5}

\newcommand{\afContrastExt}{\chg{+0.5}}
\newcommand{\afContrastExtLo}{\chg{$-$4.0}}
\newcommand{\afContrastExtHi}{\chg{4.2}}
\newcommand{\afContrastPairs}{\chg{+0.8}}
\newcommand{\afContrastPairsLo}{\chg{$-$4.0}}
\newcommand{\afContrastPairsHi}{\chg{4.9}}
\newcommand{\afContrastSsr}{\chg{+0.7}}
\newcommand{\afContrastSsrLo}{\chg{$-$7.3}}
\newcommand{\afContrastSsrHi}{\chg{7.6}}
\newcommand{\afContrastSsd}{\chg{+0.2}}
\newcommand{\afContrastSsdLo}{\chg{$-$2.9}}
\newcommand{\afContrastSsdHi}{\chg{3.0}}
\newcommand{\afContrastP}{\chg{+0.7}}

\newcommand{\afContrastR}{\chg{+0.3}}

\newcommand{\afPackageExt}{\chg{+4.7}}
\newcommand{\afPackageExtLo}{\chg{0.8}}
\newcommand{\afPackageExtHi}{\chg{8.6}}
\newcommand{\afPackagePairs}{\chg{+5.4}}
\newcommand{\afPackagePairsLo}{\chg{1.6}}
\newcommand{\afPackagePairsHi}{\chg{9.4}}
\newcommand{\afPackageSsr}{\chg{+11.3}}
\newcommand{\afPackageSsrLo}{\chg{4.2}}
\newcommand{\afPackageSsrHi}{\chg{18.5}}
\newcommand{\afPackageSsd}{\chg{$-$1.6}}
\newcommand{\afPackageSsdLo}{\chg{$-$5.0}}
\newcommand{\afPackageSsdHi}{\chg{1.4}}
\newcommand{\afPackageP}{\chg{+2.1}}

\newcommand{\afPackageR}{\chg{$-$0.0}}

\newcommand{\paArmOneExt}{\chg{+5.9}}
\newcommand{\paArmOneExtLo}{\chg{1.2}}
\newcommand{\paArmOneExtHi}{\chg{10.7}}
\newcommand{\paArmOnePairs}{\chg{+7.5}}
\newcommand{\paArmOnePairsLo}{\chg{2.6}}
\newcommand{\paArmOnePairsHi}{\chg{12.6}}
\newcommand{\paArmOneSsd}{\chg{$-$1.4}}
\newcommand{\paArmOneSsdLo}{\chg{$-$5.6}}
\newcommand{\paArmOneSsdHi}{\chg{2.8}}
\newcommand{\paArmOneSsr}{\chg{+13.4}}
\newcommand{\paArmOneSsrLo}{\chg{4.9}}
\newcommand{\paArmOneSsrHi}{\chg{22.2}}
\newcommand{\paArmOneP}{\chg{+4.8}}

\newcommand{\paArmOneR}{\chg{+0.1}}

\newcommand{\afShown}{0}
\newcommand{\afPackageShare}{\chg{91}}
\newcommand{\afAvailable}{1}

\newcommand{\daPoolBad}{\chg{14}}

\newcommand{\dsSsdTrain}{21{,}816}
\newcommand{\dsSpkTrain}{867}

\newcommand{\dsSsrTrain}{\chg{20{,}821}}
\newcommand{\dsSsrSets}{\chg{7{,}317}}

\newcommand{\mvOneP}{$-$0.6}
\newcommand{\mvOnePLo}{$-$1.9}
\newcommand{\mvOnePHi}{0.7}
\newcommand{\mvOnePairs}{$-$1.6}
\newcommand{\mvOnePairsLo}{$-$5.1}
\newcommand{\mvOnePairsHi}{2.0}
\newcommand{\mvOneR}{$-$1.2}
\newcommand{\mvOneRLo}{$-$2.6}
\newcommand{\mvOneRHi}{0.2}
\newcommand{\mvFourP}{$-$0.2}
\newcommand{\mvFourPLo}{$-$1.5}
\newcommand{\mvFourPHi}{1.1}
\newcommand{\mvFourPairs}{$-$0.2}
\newcommand{\mvFourPairsLo}{$-$4.0}
\newcommand{\mvFourPairsHi}{4.0}
\newcommand{\mvFourR}{+0.2}
\newcommand{\mvFourRLo}{$-$0.6}
\newcommand{\mvFourRHi}{1.0}

\newcommand{\mvNsets}{253}
\newcommand{\lpPairsSA}{$-$0.4}
\newcommand{\lpPairsSALo}{$-$1.2}
\newcommand{\lpPairsSAHi}{0.0}
\newcommand{\lpPairsSB}{$-$0.4}
\newcommand{\lpPairsSBLo}{$-$2.0}
\newcommand{\lpPairsSBHi}{0.8}

\newcommand{\lpPSA}{+0.1}
\newcommand{\lpPSALo}{$-$0.2}
\newcommand{\lpPSAHi}{0.4}
\newcommand{\lpRSA}{$-$0.3}
\newcommand{\lpRSALo}{$-$0.6}
\newcommand{\lpRSAHi}{$-$0.0}
\newcommand{\lpPSB}{$-$0.1}
\newcommand{\lpPSBLo}{$-$0.6}
\newcommand{\lpPSBHi}{0.4}
\newcommand{\lpRSB}{$-$0.2}
\newcommand{\lpRSBLo}{$-$0.5}
\newcommand{\lpRSBHi}{0.1}
\newcommand{\lcLocP}{$-$0.4}
\newcommand{\lcLocPLo}{$-$1.6}
\newcommand{\lcLocPHi}{0.8}
\newcommand{\lcLocR}{+0.1}
\newcommand{\lcLocRLo}{$-$0.5}
\newcommand{\lcLocRHi}{0.8}

\newcommand{\cmpGPUh}{4{,}400}
\newcommand{\cmpGPUhIn}{4{,}200}
\newcommand{\cmpGPUhQa}{86}
\newcommand{\cmpGPUhQo}{92}

\newcommand{\trMin}{\chg{$-$0.3}}
\newcommand{\trMax}{\chg{$-$0.0}}

\newcommand{\xrNseeds}{6}

\newcommand{\jevNa}{18}
\newcommand{\jevNb}{28}
\newcommand{\jevNc}{31}
\newcommand{\jevNd}{37}
\newcommand{\jevNfive}{14}

\newcommand{\optNcfg}{12}

\newcommand{\tabErosionRows}{
per category, 3$\times$r8 & \erPrivR{} {\scriptsize[\erPrivRLo, \erPrivRHi]} & \erPrivRsem & \erPrivRsnd & \erPrivP & \erPrivProm & \erPrivG \\
shared, r8 & \erShEightR{} {\scriptsize[\erShEightRLo, \erShEightRHi]} & \erShEightRsem & \erShEightRsnd & \erShEightP & \erShEightProm & \erShEightG \\
shared, r24 & \erShTwentyfourR{} {\scriptsize[\erShTwentyfourRLo, \erShTwentyfourRHi]} & \erShTwentyfourRsem & \erShTwentyfourRsnd & \erShTwentyfourP & \erShTwentyfourProm & \erShTwentyfourG \\}
\newcommand{\tabReplayRows}{
per category + replay & \rpR{} {\scriptsize[\rpRLo, \rpRHi]} & \rpRsem & \rpRsnd & \rpP & \rpPhel & \rpG \\}
\newcommand{\tabPaRows}{
A0 matched replay & \paArmRepExt{} {\footnotesize[\paArmRepExtLo, \paArmRepExtHi]} & \paArmRepPairs{} {\footnotesize[\paArmRepPairsLo, \paArmRepPairsHi]} & \paArmRepSsd{} {\footnotesize[\paArmRepSsdLo, \paArmRepSsdHi]} & \paArmRepSsr{} {\footnotesize[\paArmRepSsrLo, \paArmRepSsrHi]} & \paArmRepP & \paArmRepR \\
A1 AF-JEV (contrast sets, CE) & \paArmCeExt{} {\footnotesize[\paArmCeExtLo, \paArmCeExtHi]} & \paArmCePairs{} {\footnotesize[\paArmCePairsLo, \paArmCePairsHi]} & \paArmCeSsd{} {\footnotesize[\paArmCeSsdLo, \paArmCeSsdHi]} & \paArmCeSsr{} {\footnotesize[\paArmCeSsrLo, \paArmCeSsrHi]} & \paArmCeP & \paArmCeR \\
A2 contrast sets, set loss & \paArmSetExt{} {\footnotesize[\paArmSetExtLo, \paArmSetExtHi]} & \paArmSetPairs{} {\footnotesize[\paArmSetPairsLo, \paArmSetPairsHi]} & \paArmSetSsd{} {\footnotesize[\paArmSetSsdLo, \paArmSetSsdHi]} & \paArmSetSsr{} {\footnotesize[\paArmSetSsrLo, \paArmSetSsrHi]} & \paArmSetP & \paArmSetR \\
A3 set loss, shuffled sets & \paArmShufExt{} {\footnotesize[\paArmShufExtLo, \paArmShufExtHi]} & \paArmShufPairs{} {\footnotesize[\paArmShufPairsLo, \paArmShufPairsHi]} & \paArmShufSsd{} {\footnotesize[\paArmShufSsdLo, \paArmShufSsdHi]} & \paArmShufSsr{} {\footnotesize[\paArmShufSsrLo, \paArmShufSsrHi]} & \paArmShufP & \paArmShufR \\
A4 one version per sentence, CE & \paArmOneExt{} {\footnotesize[\paArmOneExtLo, \paArmOneExtHi]} & \paArmOnePairs{} {\footnotesize[\paArmOnePairsLo, \paArmOnePairsHi]} & \paArmOneSsd{} {\footnotesize[\paArmOneSsdLo, \paArmOneSsdHi]} & \paArmOneSsr{} {\footnotesize[\paArmOneSsrLo, \paArmOneSsrHi]} & \paArmOneP & \paArmOneR \\
\midrule
A1 $-$ A0 & \paDataRepExt{} {\footnotesize[\paDataRepExtLo, \paDataRepExtHi]} & \paDataRepPairs{} {\footnotesize[\paDataRepPairsLo, \paDataRepPairsHi]} & \paDataRepSsd{} {\footnotesize[\paDataRepSsdLo, \paDataRepSsdHi]} & \paDataRepSsr{} {\footnotesize[\paDataRepSsrLo, \paDataRepSsrHi]} & \paDataRepP & \paDataRepR \\
A2 $-$ A0 & \paLossRepExt{} {\footnotesize[\paLossRepExtLo, \paLossRepExtHi]} & \paLossRepPairs{} {\footnotesize[\paLossRepPairsLo, \paLossRepPairsHi]} & \paLossRepSsd{} {\footnotesize[\paLossRepSsdLo, \paLossRepSsdHi]} & \paLossRepSsr{} {\footnotesize[\paLossRepSsrLo, \paLossRepSsrHi]} & \paLossRepP & \paLossRepR \\
A2 $-$ A1 & \paLossDataExt{} {\footnotesize[\paLossDataExtLo, \paLossDataExtHi]} & \paLossDataPairs{} {\footnotesize[\paLossDataPairsLo, \paLossDataPairsHi]} & \paLossDataSsd{} {\footnotesize[\paLossDataSsdLo, \paLossDataSsdHi]} & \paLossDataSsr{} {\footnotesize[\paLossDataSsrLo, \paLossDataSsrHi]} & \paLossDataP & \paLossDataR \\
A2 $-$ A3 & \paLossShufExt{} {\footnotesize[\paLossShufExtLo, \paLossShufExtHi]} & \paLossShufPairs{} {\footnotesize[\paLossShufPairsLo, \paLossShufPairsHi]} & \paLossShufSsd{} {\footnotesize[\paLossShufSsdLo, \paLossShufSsdHi]} & \paLossShufSsr{} {\footnotesize[\paLossShufSsrLo, \paLossShufSsrHi]} & \paLossShufP & \paLossShufR \\
A1 $-$ A4 & \afContrastExt{} {\footnotesize[\afContrastExtLo, \afContrastExtHi]} & \afContrastPairs{} {\footnotesize[\afContrastPairsLo, \afContrastPairsHi]} & \afContrastSsd{} {\footnotesize[\afContrastSsdLo, \afContrastSsdHi]} & \afContrastSsr{} {\footnotesize[\afContrastSsrLo, \afContrastSsrHi]} & \afContrastP & \afContrastR \\
A4 $-$ A0 & \afPackageExt{} {\footnotesize[\afPackageExtLo, \afPackageExtHi]} & \afPackagePairs{} {\footnotesize[\afPackagePairsLo, \afPackagePairsHi]} & \afPackageSsd{} {\footnotesize[\afPackageSsdLo, \afPackageSsdHi]} & \afPackageSsr{} {\footnotesize[\afPackageSsrLo, \afPackageSsrHi]} & \afPackageP & \afPackageR \\}
\newcommand{\tabTestReadRows}{
\multicolumn{2}{p{\dimexpr\columnwidth-2\tabcolsep\relax}}{\textit{Muse Spark Open (3 seeds; reference JEV (37), read during development)}} \\
JEV (37), reference & 67.5 \\
A0 matched replay & 68.1 \\
A1 AF-JEV (contrast sets, CE) & \chg{68.1} \\
A2 contrast sets, set loss & \chg{68.6} \\
A3 set loss, shuffled sets & \chg{68.7} \\
A4 single-version control & \chg{68.7} \\
A1 $-$ A0 & \chg{$-$0.0 {\scriptsize[$-$1.2, 1.2]}} \\
A1 $-$ A4 & \chg{$-$0.7 {\scriptsize[$-$1.8, 0.5]}} \\
A2 $-$ A0 & \chg{+0.5 {\scriptsize[$-$1.5, 2.4]}} \\
A2 $-$ A1 & \chg{+0.5 {\scriptsize[$-$1.6, 2.7]}} \\
A2 $-$ A3 & \chg{$-$0.2 {\scriptsize[$-$1.8, 1.6]}} \\
A3 $-$ A0 & \chg{+0.6 {\scriptsize[$-$0.7, 2.1]}} \\
A4 $-$ A0 & \chg{+0.6 {\scriptsize[$-$0.7, 2.0]}} \\
\midrule
\multicolumn{2}{p{\dimexpr\columnwidth-2\tabcolsep\relax}}{\textit{Qwen2-Audio (3 seeds; released model read during development)}} \\
released model & 57.7 \\
anchor (reference) & 63.0 \\
A0 matched replay & 63.6 \\
A1 AF-JEV (contrast sets, CE) & 63.4 \\
A1 $-$ A0 & $-$0.2 {\scriptsize[$-$1.0, 0.6]} \\
\midrule
\multicolumn{2}{p{\dimexpr\columnwidth-2\tabcolsep\relax}}{\textit{Qwen3-Omni (3 seeds; released model read during development)}} \\
released model & 67.8 \\
anchor (reference) & 67.7 \\
A0 matched replay & 68.7 \\
A1 AF-JEV (contrast sets, CE) & 68.3 \\
A1 $-$ A0 & $-$0.3 {\scriptsize[$-$1.3, 0.6]} \\}
\newcommand{\tabBenchRows}{
\multicolumn{9}{@{}l}{\textit{Choice, accuracy \% $\uparrow$}} \\
acoustic scene & CochlScene & 7{,}687 & \textbf{83.1} & \chg{82.0} & 55.7 & 79.2 & 79.9\textsuperscript{2Or} & 79.9 Optio-Audio-Jev\textsuperscript{o}~\cite{burdisso2026optio} \\
instrument family & NSynth & 4{,}096 & 77.7 & \chg{77.2} & 50.1 & 73.4 & 76.8\textsuperscript{2Os} & \textbf{81.7} AF-Next-Instruct~\cite{afnext2026} \\
non-speech vocal sound & NonSpeech7k & 725 & \textbf{96.4} & \chg{\textbf{96.4}} & 81.8 & 92.7 & 96.3\textsuperscript{2Ja} & 96.3 Optio-Audio-Jev\textsuperscript{o}~\cite{burdisso2026optio} \\
emotion & MELD (audio) & 2{,}610 & \textbf{61.0} & \chg{{60.9}} & 54.7 & 56.9 & 60.8 \textsuperscript{3Js} & 60.8 Optio-Audio-Jev\textsuperscript{o}~\cite{burdisso2026optio} \\
audio reasoning & MMAU test-mini & 1{,}000 & \textbf{79.2} & \chg{79.0} & 64.4 & {78.9} & 77.6\textsuperscript{3Ja} & {78.9} Qwen-Audio-Jev\textsuperscript{q}~\cite{chen2026qwenaudiojev} \\
speaker gender & VoxCeleb1 gender & 5{,}004 & \textbf{99.1} & \textbf{99.1} & 98.6 & -- & n.c. & -- \\
\midrule
\multicolumn{9}{@{}l}{\textit{Noul, EER \% $\downarrow$}} \\
speaker verification & VoxCeleb1-O (cl.) & 37{,}611 & 0.65 & 0.65 & (39.42)\textsuperscript{m} & 5.66 & (8.10)\textsuperscript{3Os} & \textbf{0.29} ReDimNet2-B6~\cite{yakovlev2026redimnet2} \\
 & VoxCeleb1-E (cl.) & 579{,}818 & 0.85 & 0.85 & -- & -- & -- & \textbf{0.51} W2V-BERT 2.0~\cite{yakovlev2026redimnet2} \\
 & VoxCeleb1-H (cl.) & 550{,}894 & 1.22 & 1.22 & -- & -- & -- & \textbf{0.99} ReDimNet2-B6~\cite{yakovlev2026redimnet2} \\
audio QA & Clotho-AQA (yes/no) & 1{,}892 & \textbf{16.13} & \chg{{16.24}} & 19.79 & 22.36 & {16.91}\textsuperscript{3Ja} & 16.91 Optio-Audio-Jev\textsuperscript{o}~\cite{burdisso2026optio} \\
deepfake detection & In-the-Wild & 31{,}779 & \textbf{0.76} & \textbf{0.76} & 48.31 & 33.36 & n.c. & 0.91 DF-Arena-1B~\cite{xiao2026verispoof} \\
\midrule
\multicolumn{9}{@{}l}{\textit{Score, normalised MAE $\downarrow$}} \\
speech quality & NISQA overall & 712 & \textbf{0.078} & \textbf{0.078} & 0.190 & 0.111 & -- & -- \\
 & NISQA noise & 712 & \textbf{0.081} & \textbf{0.081} & 0.150 & 0.146 & -- & -- \\
 & NISQA coloration & 712 & \textbf{0.076} & \textbf{0.076} & 0.152 & 0.099 & -- & -- \\
 & NISQA discont. & 712 & \textbf{0.070} & \textbf{0.070} & 0.184 & 0.120 & -- & -- \\
 & NISQA loudness & 712 & \textbf{0.095} & \textbf{0.095} & 0.179 & 0.147 & -- & -- \\
synthetic-speech MOS & BVCC & 1{,}066 & \textbf{0.083} & \textbf{0.083} & 0.244 & 0.097 & -- & -- \\}

\newcommand{\latARatioMin}{1.9}
\newcommand{\latARatioMax}{2.0}

\newcommand{\latNreq}{160}

\newcommand{\latRowJFive}{5\,s & 888 (966) & 1{,}664 (1{,}832) & 1.9$\times$ & 6{,}390 (6{,}648) & 7.2$\times$ \\}
\newcommand{\latRowJTen}{10\,s & 892 (976) & 1{,}671 (1{,}882) & 1.9$\times$ & 6{,}409 (6{,}708) & 7.2$\times$ \\}
\newcommand{\latRowJThirty}{30\,s & 895 (972) & 1{,}712 (1{,}885) & 1.9$\times$ & 6{,}454 (6{,}614) & 7.2$\times$ \\}
\newcommand{\latRowAFive}{5\,s & 1{,}089 (1{,}765) & 2{,}221 (2{,}371) & 2.0$\times$ & 8{,}352 (8{,}539) & 7.7$\times$ \\}
\newcommand{\latRowATen}{10\,s & 1{,}090 (1{,}782) & 2{,}156 (2{,}402) & 2.0$\times$ & 8{,}445 (8{,}659) & 7.7$\times$ \\}
\newcommand{\latRowAThirty}{30\,s & 1{,}107 (1{,}798) & 2{,}153 (2{,}368) & 1.9$\times$ & 8{,}385 (8{,}581) & 7.6$\times$ \\}

\newcommand{\budSeedsPosAll}{\chg{9}}
\newcommand{\tabBudgetRows}{
0.5$\times$ (1/6) & +4.7 & \chg{+6.6} & \chg{+1.9 \ci{$-$1.6}{5.5}} & $-$0.7 & \chg{$-$0.1} & +12.7 & \chg{+12.6} \\
1$\times$ (1/3) & +1.2 & \chg{+6.3} & \chg{+5.2 \ci{1.1}{9.4}} & +0.1 & \chg{+0.4} & +12.3 & \chg{+12.0} \\
2$\times$ (2/3) & +2.7 & \chg{+6.8} & \chg{+4.1 \ci{$-$0.2}{8.6}} & +1.4 & \chg{+1.8} & +11.8 & \chg{+11.6} \\
}

\newcommand{\scBvccUttSrcc}{0.895}
\newcommand{\scBvccSysSrcc}{0.938}
\newcommand{\scBvccPubUttSrcc}{0.897}
\newcommand{\scBvccPubSysSrcc}{0.939}
\newcommand{\scNisqaHigher}{10}

\newcommand{\tabScoreBvccRows}{
JEV (37) = AF-JEV (53) & 0.177 & 0.896 & 0.895 & 0.101 & 0.938 & 0.938 \\
AudioJev$^\dagger$ & 1.418 & 0.097 & 0.102 & 1.138 & 0.081 & 0.094 \\
UTMOS22 single$^\dagger$ & 0.245 & 0.883 & 0.885 & 0.111 & 0.940 & \textbf{0.940} \\
SSL-MOS B01$^\dagger$ & 0.276 & 0.870 & 0.869 & 0.148 & 0.924 & 0.922 \\
VMC22 best & \textbf{0.165} & \textbf{0.900} & \textbf{0.897} & \textbf{0.090} & \textbf{0.941} & 0.939 \\
RAMP & 0.195 & 0.881 & 0.881 & 0.097 & 0.931 & 0.932 \\}
\newcommand{\tabScoreNisqaRows}{
MOS & \textbf{0.96} & 0.95 & \textbf{0.96} & 0.95 & \textbf{0.94} & 0.90 \\
noisiness & \textbf{0.97} & 0.95 & \textbf{0.96} & 0.95 & \textbf{0.84} & 0.76 \\
coloration & 0.94 & 0.94 & 0.91 & 0.91 & \textbf{0.94} & 0.87 \\
discontinuity & 0.97 & 0.97 & \textbf{0.96} & 0.91 & \textbf{0.93} & 0.83 \\
loudness & 0.92 & \textbf{0.96} & 0.91 & \textbf{0.95} & \textbf{0.82} & 0.71 \\}

\newcommand{\aFiveExt}{\chg{+4.1}}
\newcommand{\aFiveExtLo}{\chg{0.0}}
\newcommand{\aFiveExtHi}{\chg{7.7}}

\newcommand{\aFivePkgExt}{\chg{+1.1}}
\newcommand{\aFivePkgExtLo}{\chg{$-$2.5}}
\newcommand{\aFivePkgExtHi}{\chg{4.2}}

\newcommand{\aFiveSeedsPos}{\chg{3}}
\newcommand{\aFiveShown}{0}

\newcommand{\aSevenVsAone}{+6.2}
\newcommand{\aSevenVsAoneLo}{1.9}
\newcommand{\aSevenVsAoneHi}{10.2}
\newcommand{\aSevenVsAzero}{$-$1.1}
\newcommand{\aSevenVsAzeroLo}{$-$4.3}
\newcommand{\aSevenVsAzeroHi}{1.9}
\newcommand{\aSevenSeedsPos}{3}

\newcommand{\qwExt}{\chg{+2.9}}
\newcommand{\qwExtLo}{\chg{0.4}}
\newcommand{\qwExtHi}{\chg{5.6}}

\newcommand{\qwSeedsPos}{\chg{3}}
\newcommand{\qwVsExt}{\chg{+1.4}}
\newcommand{\qwVsExtLo}{\chg{$-$0.4}}
\newcommand{\qwVsExtHi}{\chg{3.3}}

\newcommand{\qwReplicates}{1}
\newcommand{\qwDistinct}{0}

\newcommand{\qwPool}{\chg{3{,}754}}

\newcommand{\qxOwnAcc}{87.9}
\newcommand{\qxOtherAcc}{91.1}
\newcommand{\qxOwnMinusOther}{$-$3.2}
\newcommand{\qxOwnMinusOtherLo}{$-$6.2}
\newcommand{\qxOwnMinusOtherHi}{$-$0.2}
\newcommand{\qxQoSsrDelta}{+10.7}
\newcommand{\qxQoSsrAzero}{86.1}
\newcommand{\qxQoSsrAone}{96.8}
\newcommand{\qxQoSsrSeedMin}{+10}
\newcommand{\qxQoSsdDelta}{+1.3}
\newcommand{\qxQoSsdAzero}{97.9}
\newcommand{\qxQaDelta}{+18.4}
\newcommand{\qxQaAzero}{68.0}

\newcommand{\qxQoHeadroom}{77}
\newcommand{\qxQaHeadroom}{57}

\newcommand{\jOutcome}{0}

\newcommand{\jSqNew}{$-$1.3}
\newcommand{\jSqNewLo}{$-$1.6}
\newcommand{\jSqNewHi}{$-$0.9}

\newcommand{\jSqExt}{$-$0.2}
\newcommand{\jSqExtLo}{$-$1.8}
\newcommand{\jSqExtHi}{1.3}
\newcommand{\jSqGG}{+0.1}
\newcommand{\jSqGGLo}{$-$1.0}
\newcommand{\jSqGGHi}{1.2}

\newcommand{\jTabRows}{new skills (13) & 69.1 & $-$1.3 [$-$1.6, $-$0.9] & $-$1.3 [$-$1.6, $-$0.9] \\
\quad batch 1 & 73.6 & $-$1.2 [$-$1.5, $-$0.9] & $-$0.2 [$-$0.8, 0.3] \\
\quad batch 2 & 56.6 & $-$2.1 [$-$3.4, $-$0.7] & $-$1.6 [$-$2.9, $-$0.3] \\
\quad batch 3 & 75.9 & $-$0.5 [$-$1.0, $-$0.1] & $-$2.2 [$-$2.8, $-$1.6] \\
new-skill gap & 38.3 & $-$1.4 [$-$1.9, $-$0.9] & $-$1.2 [$-$1.7, $-$0.8] \\
R & +0.5 & +0.2 [$-$0.2, 0.6] & +0.1 [$-$0.2, 0.5] \\
P & $-$0.4 & +0.3 [$-$0.5, 1.1] & +0.1 [$-$0.7, 1.0] \\
Pairs\textsubscript{all} & $-$1.6 & $-$0.2 [$-$1.8, 1.3] & $-$0.1 [$-$1.6, 1.5] \\
prosody gap & +0.6 & +0.1 [$-$1.0, 1.2] & +0.2 [$-$1.1, 1.5] \\}

\newcommand{\oaDevThree}{\chg{$-$0.1}}
\newcommand{\oaDevThreeLo}{\chg{$-$0.7}}
\newcommand{\oaDevThreeHi}{\chg{0.5}}

\newcommand{\oaAdopt}{0}

\newcommand{\rlEce}{\chg{+1.4}}
\newcommand{\rlEceLo}{\chg{1.1}}
\newcommand{\rlEceHi}{\chg{1.6}}

\newcommand{\rcEce}{\chg{+2.2}}
\newcommand{\rcEceLo}{\chg{1.8}}
\newcommand{\rcEceHi}{\chg{2.4}}

\newcommand{\rlrcEce}{\chg{$-$0.8}}
\newcommand{\rlrcEceLo}{\chg{$-$0.9}}
\newcommand{\rlrcEceHi}{\chg{$-$0.6}}

\newcommand{\rlOutcome}{0}

\newcommand{\kdOutcome}{1}
\newcommand{\kdLambda}{3}
\newcommand{\kdDevb}{\chg{+0.9}}
\newcommand{\kdDevbLo}{\chg{0.4}}
\newcommand{\kdDevbHi}{\chg{1.3}}

\newcommand{\kdExtPass}{0}

\newcommand{\kdGGPass}{0}

\newcommand{\kdTabRows}{
dev mean (4 configs) & \chg{+0.9 \ci{0.4}{1.3}} & +0.8 \ci{0.5}{1.2} & \chg{$-$0.2 \ci{$-$0.6}{0.3}} & \chg{$-$0.2 \ci{$-$0.6}{0.1}} \\
\quad CochlScene & \chg{+0.7 \ci{$-$0.2}{1.5}} & +0.7 \ci{$-$0.4}{1.8} & \chg{$-$0.5 \ci{$-$1.6}{0.7}} & \chg{$-$0.4 \ci{$-$1.3}{0.5}} \\
\quad MELD & \chg{+2.5 \ci{0.6}{4.3}} & +3.0 \ci{1.7}{4.3} & \chg{$-$0.2 \ci{$-$2.1}{1.7}} & \chg{+0.3 \ci{$-$0.7}{1.3}} \\
\quad NonSpeech7k & \chg{+0.1 \ci{$-$1.3}{1.4}} & +0.1 \ci{$-$1.6}{1.7} & \chg{0.0 \ci{$-$1.7}{1.7}} & \chg{0.0 \ci{$-$0.6}{0.6}} \\
\quad NSynth & \chg{+0.4 \ci{$-$0.3}{1.1}} & $-$0.4 \ci{$-$1.7}{0.9} & \chg{0.0 \ci{$-$1.7}{1.6}} & \chg{$-$0.8 \ci{$-$1.6}{0.0}} \\
R & \chg{+0.3 \ci{$-$0.3}{1.0}} & +0.4 \ci{$-$0.5}{1.2} & \chg{+0.2 \ci{$-$0.6}{1.1}} & \chg{+0.3 \ci{$-$0.3}{0.9}} \\
G & \chg{+0.2 \ci{$-$0.1}{0.5}} & $-$0.4 \ci{$-$0.8}{$-$0.1} & \chg{+0.4 \ci{0.1}{0.7}} & \chg{$-$0.3 \ci{$-$0.6}{0.1}} \\
P & \chg{$-$0.7 \ci{$-$2.1}{0.8}} & $-$0.1 \ci{$-$1.2}{1.0} & \chg{+2.0 \ci{0.4}{3.6}} & \chg{+2.6 \ci{1.4}{3.7}} \\
Pairs\textsubscript{all} & \chg{$-$1.5 \ci{$-$4.8}{1.7}} & +0.8 \ci{$-$2.2}{3.9} & \chg{+2.8 \ci{$-$0.9}{6.6}} & \chg{+5.2 \ci{1.7}{8.6}} \\
real $-$ silent gap & \chg{$-$2.1 \ci{$-$4.4}{0.3}} & +0.2 \ci{$-$1.8}{2.2} & \chg{+0.4 \ci{$-$1.9}{2.9}} & \chg{+2.7 \ci{0.6}{4.8}} \\
}

\newcommand{\rbJevOffq}{$-$3.6}
\newcommand{\rbJevOffqLo}{$-$5.2}
\newcommand{\rbJevOffqHi}{$-$2.1}

\newcommand{\rbAoneOffq}{\chg{$-$4.3}}
\newcommand{\rbAoneOffqLo}{\chg{$-$6.2}}
\newcommand{\rbAoneOffqHi}{\chg{$-$2.4}}

\newcommand{\rbDOffq}{\chg{+4.3}}
\newcommand{\rbDOffqLo}{\chg{1.6}}
\newcommand{\rbDOffqHi}{\chg{7.2}}
\newcommand{\rbDChg}{\chg{$-$1.8}}
\newcommand{\rbDChgLo}{\chg{$-$2.8}}
\newcommand{\rbDChgHi}{\chg{$-$0.9}}

\newcommand{\rbAAOffq}{\chg{+0.9}}
\newcommand{\rbAAOffqLo}{\chg{$-$2.4}}
\newcommand{\rbAAOffqHi}{\chg{4.2}}
\newcommand{\rbAAChg}{\chg{+0.1}}
\newcommand{\rbAAChgLo}{\chg{$-$0.8}}
\newcommand{\rbAAChgHi}{\chg{1.2}}

\newcommand{\rbFloorFlips}{38}
\newcommand{\rbFloorN}{5,352}

\newcommand{\rbNmeld}{1,100}

\newcommand{\hxNodd}{2,735}
\newcommand{\hxSeeds}{6}
\newcommand{\hxWeak}{\chg{$-$0.6}}
\newcommand{\hxWeakLo}{\chg{$-$1.7}}
\newcommand{\hxWeakHi}{\chg{0.5}}
\newcommand{\hxCtrl}{\chg{$-$0.1}}

\newcommand{\obWinRows}{CochlScene, NSynth, NonSpeech7k, MELD, MMAU test-mini, Clotho-AQA}
\newcommand{\tabOptBestRows}{
CochlScene & \textbf{83.1} & JEV (37) & 13 & 79.9\textsuperscript{2Or} & 83.1 & \chg{82.0} \\
NSynth & \textbf{77.8} & A0 s0 & 13 & 76.8\textsuperscript{2Os} & 77.7 & \chg{77.2} \\
NonSpeech7k & \chg{\textbf{96.5}} & \chg{A1 s3} & 13 & 96.3\textsuperscript{2Ja} & 96.4 & \chg{96.4} \\
MELD (audio) & \textbf{61.0} & JEV (37) & 13 & 60.8\textsuperscript{3Js} & 61.0 & \chg{60.9} \\
MMAU test-mini & \chg{\textbf{79.3}} & \chg{A2 s0} & 16 & 77.6\textsuperscript{3Ja} & 79.2 & \chg{79.0} \\
Clotho-AQA (yes/no) & \textbf{16.04} & A0 s2 & 13 & 16.91\textsuperscript{3Ja} & 16.13 & \chg{16.24} \\}

\newcommand{\cntObWin}{6}

\newcommand{\cntObN}{6}

\newcommand{\prGender}{99.8}
\newcommand{\prGenderTxt}{58.4}
\newcommand{\prEmo}{92.7}
\newcommand{\prEmoTxt}{19.7}
\newcommand{\kdGapAoneAbs}{\chg{0.9}}

\newcommand{\grNtab}{13}

\newcommand{\ci}[2]{{\scriptsize[#1, #2]}}

\title{AF-JEV: Audio-Faithful JEV Models That Keep Listening as They Learn New Skills}
\author{{\small\bfseries Yang Liu\thanks{Corresponding author: yangliuav@gmail.com}\quad Yifeng Fan\quad Li Wan\quad Yiteng Huang\quad Florian Pinel\quad Yong Xu\quad Jinxi Guo}\\
{\small\bfseries Surya Appini\quad Ankur Bansal\quad Yangyang Shi\quad Saurabh Adya\quad Ming Sun\quad Florian Metze\quad Ahmed Aly}\\
Meta\\
{\small\texttt{\{yangliuai, yifeng, wwanli, yah, fpinel, yongxu, jinxiguo\}@meta.com}}\\
{\small\texttt{\{asurya, anbansal, yyshi, sadya, sunming425, fmetze, ahhegazy\}@meta.com}}}

\begin{document}
\maketitle

\begin{abstract}
Many audio applications need fast decisions, for example about who is speaking, how, and where, rather than transcripts. Recent JEV
models make audio decisions in a single forward pass, without decoding an answer. Training a JEV model, however, remains
a challenge: when new skills are added with adapters and no replay, the model stops listening. We propose AF-JEV (Audio-Faithful JEV),
a JEV model built on the open-weight Muse Spark Open and trained with Prosody-Contrast Replay (PCR); it performs selection, binary judgement, and scoring through three
primitives: Choice, Noul, and Score. Rather than replaying more generic data, PCR selects replay data that makes the
model listen: within the same compute budget, it replaces part of the replay with stress items whose answer depends on
the emphasis. AF-JEV improves same-text
stress pairs by \paDataRepExt{} points over matched replay with no detectable penalty to other skills. Extended to 53
tasks, it matches or outperforms AudioJev, Qwen-Audio-Jev, and Optio-Audio-Jev on all directly comparable benchmark configurations.
Experiments on Qwen2-Audio further confirm that PCR is model-agnostic. What is replayed, not only how much, decides whether a JEV model keeps listening.
\end{abstract}

\begin{figure*}[t]
\centering
\resizebox{\textwidth}{!}{
\includegraphics{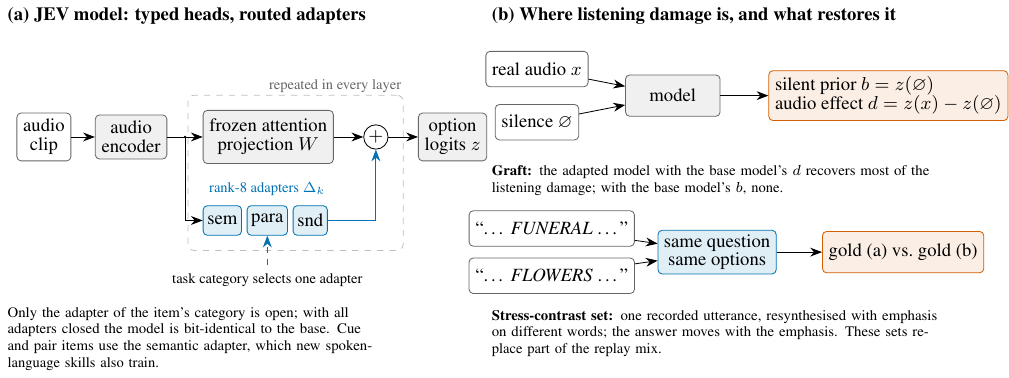}}
\caption{Overview. (a)~Adapters are routed by task category on a frozen base. (b)~Top: we split each answer into a
silent prior and an audio effect and swap one part between the adapted and the base model (Sec.~\ref{sec:diag}).
Bottom: AF-JEV, stress-labelled data built as contrast sets in which only the emphasised word, and with it the correct answer, changes
(Sec.~\ref{sec:abl}; full example in Fig.~\ref{fig:example}).}
\label{fig:overview}
\end{figure*}

\section{Introduction}
Beyond transcription, audio systems increasingly need judgements about the speaker, the speaking style, and the acoustic scene~\cite{chen2026qwenaudiojev}. Smart glasses, for example, must tell who is speaking and when, in what tone,
in which scene and whether there is noise. Such decisions must be computationally cheap: a generated answer requires one decoding step per
token, and on our model even a two-token generated answer is slower than a single-pass decision (App.~\ref{app:latency}).

Large audio language models extend text LLMs with audio encoders. Open models include
SALMONN~\cite{tang2023salmonn}, Qwen-Audio~\cite{chu2023qwenaudio}, Qwen2-Audio~\cite{chu2024qwen2audio}, Audio
Flamingo 2 and 3~\cite{ghosh2025af2,goel2025af3}, Kimi-Audio~\cite{kimiaudio2025}, Step-Audio~\cite{huang2025stepaudio},
Phi-4-multimodal~\cite{microsoft2025phi4mini}, and Qwen3-Omni~\cite{xu2025qwen3omni}; GPT-4o~\cite{openai2024gpt4o} and
Gemini~\cite{comanici2025gemini25} are proprietary examples, and Muse Spark Open is an open-weight mixture-of-experts
model that also accepts audio~\cite{musesparkopen2026}. These models are built to generate text, and some also speech.
Used as classifiers, they require one decoding step per answer token and are not trained to give calibrated scores over a
fixed answer set.

JEV models~\cite{almeida2026jev} answer such questions in one forward pass by reading decision heads, which is
what these applications need. AudioJev~\cite{lv2026audiojev} fully fine-tunes an omni model to score supplied
alternatives, with an objective making scores order-robust; Qwen-Audio-Jev~\cite{chen2026qwenaudiojev}
fine-tunes an audio LLM and adds a head with three readouts: Choice, Noul, and Score.
Both, like the concurrent Optio-Audio-Jev~\cite{burdisso2026optio}, fine-tune fully or with LoRA on a task set fixed before training, AudioJev in three stages that grow toward it; none adds skills through adapters to a frozen, already trained JEV model while measuring prosodic-cue use. DuplexJev's stress variant~\cite{jin2026duplexjev,duplexjev2026stress} adds stress questions to a trained decision model with LoRA and reports retention.

We build a JEV model on Muse Spark Open and extend it with new skills through adapters. The backbone weights are never changed and the JEV parameters are stored apart from them, so the released model's abilities are kept: loading the adapters, audio bridge, and heads switches the model to JEV mode for fast decisions, and removing them restores the released model. JEV models keep growing: new decision skills arrive after the initial release, retraining on every task for each release is computationally costly, and every earlier skill must keep working, so we add skills to the trained model. In this setting we find a distinct failure: extended with new skills without replay, our model largely stops using prosodic cues. Speech LLMs are known to encode prosody but to underuse it~\cite{peng2026ignored,koduru2026heard,peng2026beyond}, and answers are often driven by text priors~\cite{chen2025listen,foo2026glitters,pang2026voxparadox,yosha2025stresstest}; after such skill
addition, a stress and prominence panel falls by 15.9 points and old skills by 5.2
on average. We call this ``listening damage''; it is expressed in the model's response to audio.

We therefore propose \emph{Prosody-Contrast Replay (PCR)}, a new replay strategy, and \emph{AF-JEV (Audio-Faithful JEV)}, the JEV model trained with it. Replay repairs most listening damage; PCR
goes further at the same compute. It keeps the replay compute budget but spends a share of it on new, acoustically verified
stress-meaning items whose answer depends on the emphasis (Fig.~\ref{fig:overview}b), in place of already-seen synthetic stress items. Every confirmatory experiment was pre-registered: each had a written plan, a frozen scorer, and, where a claim depends on
it, a decision rule before its own runs were read; Secs.~\ref{sec:abl}--\ref{sec:bench} mark those registered after an earlier result was known. We evaluate our JEV model on
Choice, Noul, and Score benchmarks against AudioJev run on the same lists, Qwen-Audio-Jev's and Optio-Audio-Jev's published results, and
the best published numbers we found (Secs.~\ref{sec:bench}--\ref{sec:sota}). Our contributions:
\begin{enumerate}
\item \textbf{A switchable, extensible JEV model on Muse Spark Open.} One shared low-rank adapter, an audio bridge, and
three typed heads (Choice, Noul, Score) turn the frozen base into a 37-task JEV model, JEV~(37); routed adapters
trained with PCR add 16 skills, giving AF-JEV~(53), or simply AF-JEV. Removing them restores the released model. AF-JEV matches or exceeds the reported performance of all three compared audio JEV systems across their directly comparable benchmark configurations.

\item \textbf{PCR, a replay strategy that keeps earlier skills and keeps the model listening.} Within a matched
compute budget it improves the pre-registered same-text pair metric over matched replay with no detectable penalty to old or new
skills and it replicates on Qwen2-Audio and, in a follow-up with another option pool, on Qwen3-Omni, which starts near ceiling (App.~\ref{app:gain}). The lesson: spend the replay compute budget on verified, cue-determined items.
\item \textbf{Locating the damage: an audio-pathway diagnostic.} We split each decision into a text-only part (the same
input with silent audio) and an audio effect (real minus silent audio), and graft one model's audio effect onto another.
The diagnostic shows that adding skills damages the audio effect, not the text-only part: grafting the base model's
audio effect back recovers \grAllRecPct\,\% of the listening damage on old skills, grafting its text-only part none.
\end{enumerate}

\section{Related work}
\textbf{Backbone: Muse Spark Open.} Muse Spark Open~\cite{musesparkopen2026} is an open-weight mixture-of-experts
model released in October 2026 with 816B parameters (42B active per token), a 1M-token
context, and text, image, video, and audio input with text output. Its model card reports agentic, coding, and vision
results but no audio benchmark. Before adapting it, we checked with frozen probes that its audio path keeps gender and
emotion information (App.~\ref{app:training}).

\textbf{JEV models and decision heads.} In a JEV model~\cite{almeida2026jev,chen2026qwenaudiojev}, the input carries a
natural-language question and an answer specification: candidate descriptions for Choice, a proposition for Noul, or
ordered rating levels for Score. In Qwen-Audio-Jev the decision head is three linear
maps from one shared state, one per primitive, with logits beyond the valid candidates or levels masked, so the
question, not a global label set, gives each output index its meaning.

Formally, a JEV model maps audio $x$ and a prompt $q$, which holds the question and an answer specification ($n$
options, a statement, or $n$ ordered levels), in one forward pass to a state at a readout position, and a typed head
$g_\tau$, $\tau\in\{$Choice, Noul, Score$\}$, turns that state into the decision:
\begin{equation}
h=f_\theta(x,q)\in\mathbb{R}^{H},\qquad \hat y=g_\tau(h),
\label{eq:jev}
\end{equation}
where $\hat y$ is a distribution over the options, the probability that the statement holds, or a distribution over the
ordered levels; no answer tokens are generated.

\textbf{Existing audio JEV models.} AudioJev~\cite{lv2026audiojev} fully fine-tunes Qwen2.5-Omni into one model that
maps a waveform, a question, and supplied alternatives to a distribution over the alternatives. Its focus is order
calibration: each training question is paired with a view in which every alternative changes position, both are
supervised, and a symmetric KL term aligns the two distributions; inference remains one forward pass. It is evaluated
mainly on Choice tasks, and its weights are public. Qwen-Audio-Jev~\cite{chen2026qwenaudiojev} has a 35B
mixture-of-experts decoder (3B active) with a full-attention encoder, and a 0.8B streaming variant. It first fine-tunes
the audio LLM on captioning, question-answering, and grounding data, then trains the head with cross-entropy (Choice),
binary cross-entropy (Noul) and a distribution and ordering objective (Score), and reports 32 configurations. Optio-Audio-Jev~\cite{burdisso2026optio} reimplements Qwen-Audio-Jev openly on Qwen2-Audio
and Qwen3-Omni (the latter with LoRA) and replaces the fixed-size heads with a readout whose size does not depend on the
number of options; Marimba~\cite{amadori2026marimba} reads typed speech decisions (turn end, keyword presence, speaker
change) from frozen ASR features. None of them extends a frozen, already trained JEV model with new skills through adapters: AudioJev grows its
task set over three fully fine-tuned stages, whereas we extend an already trained 37-task JEV model with 16 new tasks
through adapters on a frozen base; none measures whether the model uses prosodic cues. DuplexJev's stress variant (Sec.~1)
does, but reads next-token probabilities, not typed heads.

\textbf{Listening, forgetting, and stress data.} Audio LLMs represent prosody but underuse
it~\cite{peng2026ignored,koduru2026heard,huang2026heard}; paralinguistic failures can be reduced by mixing encoder
layers~\cite{pang2026voxparadox} or by targeted training~\cite{yang2026resurfacing}, and word-span interventions measure
local acoustic contributions~\cite{sailor2026aec}. Post-training improvements of audio LLMs largely persist without informative
audio~\cite{chen2026lalmpost}, and training on questions that text alone cannot answer raises reliance on the
audio~\cite{cho2026tracing}; we instead keep such items in a fixed replay compute budget while new skills are added. Multimodal
models can keep accuracy while losing grounding~\cite{chen2026hidden}, which a penalty on each modality's contribution
counters~\cite{zhang2026cmcdr}. In spoken language models replay is the strongest studied
mitigation~\cite{hsiao2025slmforget}; replay can be allocated by observed forgetting~\cite{thede2026rod}, whereas we
choose replay items by whether the audio fixes the answer. Parameter-side remedies restrict or project
updates~\cite{biderman2024loraforgets,li2018lwf,wang2023olora,liang2024inflora,tang2025loranull,fang2026nblora}, and
skill-specific adapters with a learned router reduce interference between audio skills~\cite{lee2026skillformer}; our
gate is a fixed task-category routing on a frozen JEV model. Objectives
that target audio use~\cite{chaubey2026attest,yoon2026dopd,wu2026echo,chen2026uploop,baid2026acpo} motivated our negative
controls. StressTest~\cite{yosha2025stresstest} provides same-transcript stress benchmarks and the synthetic Stress-17K;
TinyStress-15K~\cite{yosha2025whistress} is synthetic stressed speech; counterfactually augmented
data~\cite{kaushik2020cad} change only what matters. Our data resynthesise \emph{one} recorded utterance and replace part of
replay, not add to it.

\section{Method}
\label{sec:method}
\textbf{Candidate-conditioned decisions.} Our JEV model follows this design (Fig.~\ref{fig:overview}a). The prompt holds
the question and the lettered options (Choice), a statement with a yes/no instruction (Noul) or a rating instruction with
$K$ levels (Score). Three linear heads read $h$ of Eq.~\eqref{eq:jev} at the last prompt token:
\begin{align}
p_{\mathrm{C}}(k) &= \mathrm{softmax}_{k<n}\,(W_{c}h+\beta_{c})_{k},\label{eq:choice}\\
p_{\mathrm{N}}(\mathrm{true}) &= \sigma(w_{n}^{\top}h+\beta_{n}),\label{eq:noul}\\
p_{\mathrm{S}}(\ell) &= \mathrm{softmax}_{\ell<K}\,(W_{s}h+\beta_{s})_{\ell},\label{eq:score}
\end{align}
where $z=W_ch+\beta_c$ are the option logits, $W_c\in\mathbb{R}^{64\times H}$ and $W_s\in\mathbb{R}^{10\times H}$, and logits beyond the $n$ options or $K$
levels are masked. The Choice
answer is $\arg\max_k p_{\mathrm{C}}$; the rating is the expected level, scored by its normalised error. A batch
minimises the weighted mean of the row losses:
\begin{equation}
\begin{gathered}
\hat r=\sum_{\ell<K}\ell\,p_{\mathrm{S}}(\ell),\qquad e=\frac{|\hat r-r|}{K-1},\\
\mathcal{L}=\frac{\sum_i w_i\mathcal{L}_i}{\sum_i w_i},
\end{gathered}
\label{eq:loss}
\end{equation}
where $\mathcal{L}_i$ is row $i$'s loss (cross-entropy on the gold option or level for Choice and Score, binary
cross-entropy for Noul) and $w_i$ its weight. Unlike Qwen-Audio-Jev we use no separate decision token. AF-JEV trains only routed adapters; all three heads are JEV~(37)'s and stay frozen, and its rows are Choice rows except the two yes/no tasks (Noul).

\textbf{Training.} \emph{JEV~(37), the starting point of AF-JEV:} Muse Spark Open stays frozen; low-rank adapters on all decoder layers, an
audio bridge, and the three heads are trained on a multi-task mixture of mostly public audio datasets cast into the three
primitives. Its task set grew over four versions, JEV~(\jevNa) $\rightarrow$ JEV~(\jevNb) $\rightarrow$ JEV~(\jevNc) $\rightarrow$ JEV~(\jevNd); each starts from the previous version's weights and trains on all tasks so far, replaying the earlier ones. Training \jevNfive{} of the 16 new tasks into the shared adapter the same way was pre-registered and not adopted (App.~\ref{app:training}), so new skills get routed adapters instead, which can be closed to restore JEV~(37).

\textbf{Skill addition and AF-JEV.} On the frozen JEV~(37), rank-8 residual adapters sit on the attention projections:
each query, key, value, and output projection maps its input $u$ to
\begin{equation}
Wu+\Delta W_{\mathrm{JEV}}u+\sum_{j=1}^{3}g_j(q)\,s\,B_jA_ju,
\label{eq:adapter}
\end{equation}
where $W$ is the frozen base weight, $\Delta W_{\mathrm{JEV}}$ the frozen rank-64 adapter of JEV~(37), $A_j,B_j$ the rank-8 factors of category $j$
($B_j=0$ at initialisation), $s=2$, and $g(q)\in\{0,1\}^3$ a fixed one-hot or zero gate set from the row's task category before
the forward pass ($g=0$ for tasks routed to no adapter).
In the \emph{per-category} design there are three adapters (semantic, paralinguistic, sound), and each item is routed by
its task category; \emph{shared} rank-8 and rank-24 adapters are baselines (Fig.~\ref{fig:erosion}; rank 24 matches the stored parameters of the
per-category design); schedules are in Appendix~\ref{app:training}. With adapters closed the model is bit-identical to JEV~(37), checked at step~0 of every run; speaker, gender, deepfake and
quality-score tasks are routed to no adapter, so AF-JEV's outputs on them equal those of JEV~(37). A 4{,}500-step run sees 288{,}000
rows, a third of them replay of the 28 old tasks; the prosody replay holds TinyStress, Stress-17K, and Helsinki items.
Replication backbones: Appendix~\ref{app:training}.

\textbf{Data selection.} PCR replaces, one for one, the TinyStress share of the replay mix (14{,}874 rows, about
5\,\% of all rows) with items that meet four conditions: (i) the gold answer is fixed by which word carries the emphasis;
(ii) an independent acoustic re-analysis confirms that emphasis; (iii) speakers and sentences are in no evaluation list (LibriSpeech train-clean-360); (iv)
the replay compute budget is unchanged. With $\pi$ the sampling weights over datasets, the new mixture is
\begin{equation}
\pi'_{\mathrm{SC}}=\pi_{\mathrm{TS}},\qquad \pi'_{\mathrm{TS}}=0,\qquad \pi'_{D}=\pi_{D},
\label{eq:swap}
\end{equation}
where TS is TinyStress, SC the stress-contrast sets below and $D$ every other dataset, so every step samples the same number of rows from each other source.
Natural-speech replay, the new-skill stream, and the routing are unchanged.
\textbf{Stress-contrast sets.} Replay re-teaches old items, including synthetic stress items, but contains no versions of one
recording that differ only in emphasis. Our sets fill this gap: only the emphasised word changes, and the correct answer
changes with it (Fig.~\ref{fig:example}). Each version of a LibriSpeech~\cite{panayotov2015librispeech} utterance (no
evaluation speaker or sentence) is resynthesised from one WORLD analysis~\cite{morise2016world} with one word's F0,
energy and duration raised, and kept only if an independent acoustic re-analysis ranks that word first. Each set is posed two ways:
\emph{which word is stressed} (\dsSsdTrain{} items) and \emph{what is meant} (\dsSsrTrain{} items; \dsSsrSets{} sets;
\dsSpkTrain{} speakers), \chg{with interpretations written and filtered by an open-weight model}; AI-assistant audits of \chg{100} sets found
\daPoolBad{} with a faulty option (App.~\ref{app:scdata}).

\textbf{Loss.} PCR minimises Eq.~\eqref{eq:loss} with $w_i{=}1$ on rows $(x,q,y)$ drawn from $\pi'$, i.e.\ plain
cross-entropy on new skills, replay, and the new items,
\begin{equation}
\mathcal{L}(\theta)=\textstyle\sum_{D}\pi'_{D}\,\mathbb{E}_{D}\bigl[-\log p_{\tau_D}(y\mid x,q)\bigr].
\label{eq:obj}
\end{equation}

\textbf{Why the sets reward listening.} Only audio effects that differ between a set's versions can lower its loss below
the emphasis-blind floor $\log m$ (Prop.~\ref{prop:floor}, App.~\ref{app:theory}); this is necessary, not sufficient, and
does not explain the improvement (Sec.~\ref{sec:abl}).

\section{Experiments}
\label{sec:exp}
\subsection{Setup by primitive}
The JEV model is evaluated on the 17 configurations of Sec.~\ref{sec:bench}: Choice by accuracy, Noul by
EER and Score by normalised MAE, each on its official test list and all by one harness. Skill addition and AF-JEV use the 44 tasks listed in Appendix~\ref{app:tasks}, 42 asked as multiple choice
and two as yes/no questions: 28 old tasks, on 26 of which retention (R) is measured, and 16 new tasks that are added. The old
tasks are 28 of the 37 of JEV~(37) (the other nine are not replayed).
JEV~(37) grew in four stages (\jevNa{}$\rightarrow$\jevNb{}$\rightarrow$\jevNc{}$\rightarrow$\jevNd{}) by retraining
one shared adapter; past it this no longer works (\jevNfive{} new
tasks; pre-registered, App.~\ref{app:training}), so new tasks get routed adapters on the frozen JEV~(37).
The tasks were chosen for the decisions our evaluations need, not
to match other systems' benchmark suites; the prosodic-cue panel where our main finding appears is not among the shared
benchmarks of Sec.~\ref{sec:bench}.

\textbf{Metrics.} \emph{R} is the change in old-task dev accuracy relative to JEV~(37), the \emph{base model} of skill addition below: the mean of a semantic part
R\textsubscript{sem} and a sound part R\textsubscript{snd} (old emotion tasks excluded). \emph{P} is the mean change over five prosodic-cue units:
Helsinki prominence~\cite{talman2019prominence}, and word and meaning questions of StressTest and
StressPresso~\cite{yosha2025stresstest}. \emph{G} is the improvement on the new skills. \emph{Pairs} is the share of same-text
sets (one sentence, several stress positions, different correct answers) with every version answered correctly: on the \paNnat{}
natural-speech StressTest and StressPresso sets (Pairs\textsubscript{nat}) and on all \paNsets{} sets, which add \paNsyn{}
synthetic sets from held-out Stress-17K sentences (Pairs\textsubscript{all}); \paNssd{} ask which word is stressed and
\paNssr{} what is meant. All results are development results: the benchmark test lists and the public StressTest and
StressPresso test splits were consulted during development, and the other items are development splits.

\textbf{Statistics.} Values are percentage points with 95\,\% bootstrap intervals over items or
pair sets and the 2--3 seeds per arm, plus a seed-level Student-$t$ interval for AF-JEV's headline contrasts.
Sentence-clustered intervals change none by more than \chg{0.4} points, and R and G are non-inferior at the registered
margins (App.~\ref{app:stats}).

\subsection{Listening damage and where it is}
\label{sec:diag}
\begin{table}[t]
\centering\small
\caption{Change vs.\ the base model after learning 16 new tasks (points; 2 seeds). Top: no old-data replay, 3{,}000
steps. Bottom: per-category adapters with replay of the 28 old tasks, a separate run of different length and data mix
(not matched to the no-replay runs). No-replay P and prominence are point estimates.
R: retention, the change in old-task dev accuracy, the mean of its semantic (R\textsubscript{sem}) and sound
(R\textsubscript{snd}) parts; P: mean change over the five prosodic-cue units; prom.: Helsinki prominence, one of these
units; G: improvement on the new skills.}
\label{tab:erosion}
\setlength{\tabcolsep}{3pt}
\resizebox{\columnwidth}{!}{
\begin{tabular}{@{}lcccccc@{}}
\toprule
adapters & R & R\textsubscript{sem} & R\textsubscript{snd} & P & prom. & G \\
\midrule
\tabErosionRows
\midrule
\tabReplayRows
\bottomrule
\end{tabular}}
\end{table}
\begin{figure}[t]
\centering
\includegraphics{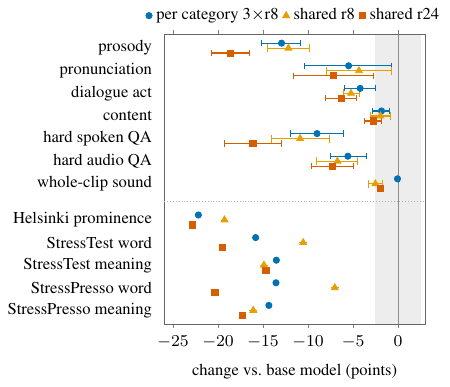}
\caption{Without replay, every adapter design loses old skills, and the listening skills lose most: the prosody family
and the five prosodic-cue units (below the dotted line) are among the largest drops, while whole-clip sound does not
move (\erPrivAdevSnd).
Bars: 95\,\% intervals (items $\times$ seeds); cue units: point estimates without intervals. Grey band: noise floor $\pm\delta$ ($\delta{=}\deltaR$, App.~\ref{app:stats}).}
\label{fig:erosion}
\end{figure}
\textbf{Without replay, listening skills erode most.} All adapter designs learn the new skills to the same degree
(G\,$\approx$\,\erPrivG) and lose old ones (Table~\ref{tab:erosion}). The prosodic-cue panel is hit hardest: \erPrivP{}
with per-category adapters and \erPrivProm{} on word prominence, while whole-clip sound classification does not move
(\erPrivAdevSnd{} \ci{\erPrivAdevSndLo}{\erPrivAdevSndHi}; Fig.~\ref{fig:erosion}). Per-category adapters beat a shared adapter of equal stored
size (R \erDiffPrivShTwentyfourR{} \ci{\erDiffPrivShTwentyfourRLo}{\erDiffPrivShTwentyfourRHi}) but still regress far
beyond $\delta$; every cue item is routed to the semantic adapter that the new spoken-language skills also train.

\textbf{Locating the damage: the audio pathway.} For the option logits $z$ of Eq.~\eqref{eq:choice} we split the answer into a \emph{silent prior} $b$ and an \emph{audio
effect} $d$, with $\varnothing$ silent audio,
\begin{equation}
b=z(\varnothing),\qquad d=z(x)-z(\varnothing),
\label{eq:split}
\end{equation}
and swap one component at a time between the adapted (ad) and the base model:
\begin{equation}
z_{d}=b^{\mathrm{ad}}+d^{\mathrm{base}},\qquad z_{b}=b^{\mathrm{base}}+d^{\mathrm{ad}}.
\label{eq:graft}
\end{equation} Over all
\grNall{} old-task units (question type $\times$ list), the adapted model's listening damage is \grAllLost{} points; giving it the base audio effect ($z_d$)
recovers \grAllRec{} of them (\grAllRecPct\,\%), giving it the base silent prior ($z_b$) changes the total by \grAllPrior{} (units with $\ge$\,2 points: Fig.~\ref{fig:graft}).
Since $z(x)=b+d$, the audio-effect graft equals the base output plus the change in the silent prior,
$z^{\mathrm{base}}(x)+(b^{\mathrm{ad}}-b^{\mathrm{base}})$, so its recovery shows this change is small.

\textbf{Replay.} Replay of the 28 old tasks leaves no detectable cue-panel difference from the base (P \rpP{}
\ci{\rpPLo}{\rpPHi}) and slightly improves old skills (R \rpR{} \ci{\rpRLo}{\rpRHi}; Table~\ref{tab:erosion}, bottom;
Fig.~\ref{fig:replay}). Replay is the baseline every remedy has to beat.
\subsection{PCR vs.\ matched replay}
\label{sec:abl}

\textbf{Design.} The arms differ only in the kind of labelled stress data in the same compute budget (the new items train the
semantic adapter, like every stress item). Four arms, 3 seeds each, 4{,}500 steps from the same checkpoint: \textbf{A0}:
matched replay of a prosody-rich mix (P \paArmRepP, R \paArmRepR{} vs.\ the base); \textbf{A1}: AF-JEV, contrast sets
with cross-entropy, half which-word and half what-is-meant rows; \textbf{A2}: the same rows with a weakest-member set
loss (a soft maximum of the members' cross-entropies, $\tau{=}0.5$); \textbf{A3}: A2 with sets reshuffled across
sentences. An arm passes against A0 if pooled Pairs\textsubscript{all} has a 95\,\% interval above zero, is positive in at
least 2 of 3 seeds, pooled P is positive, and the retention and new-skill guards hold (App.~\ref{app:gain}).\ifnum\afAvailable=1{}
A fifth arm, \textbf{A4}, registered after A1's result was known but before its own runs, has A1's recipe and
compute budget but one version per sentence.\fi

\begin{table*}[t]
\centering\small
\caption{AF-JEV (A1, stress-contrast sets) vs.\ matched replay (points; 3 seeds pooled; 95\,\% intervals). Top: each arm relative to
the base model (base: Pairs\textsubscript{all} \paBaseExt\,\%, which-word sets \paBaseSsd\,\%, what-is-meant sets
\paBaseSsr\,\%). Bottom: paired contrasts between arms\ifnum\afAvailable=1{} (A4: the single-version control)\fi. Pairs\textsubscript{all}: \paNsets{} sets
(\paNnat{} natural + \paNsyn{} synthetic); Pairs\textsubscript{nat}: the \paNnat{} natural sets; which / meant: the
\paNssd{} which-word and \paNssr{} what-is-meant sets of Pairs\textsubscript{all}; P: mean change over the five
prosodic-cue units; R: retention, the change in old-task dev accuracy.}
\label{tab:pa}
\setlength{\tabcolsep}{3.5pt}
\begin{tabular}{@{}lcccccc@{}}
\toprule
arm / contrast & Pairs\textsubscript{all} & Pairs\textsubscript{nat} & which & meant & P & R \\
\midrule
\tabPaRows
\bottomrule
\end{tabular}
\end{table*}

\textbf{Result.} AF-JEV beats matched replay on the pre-registered primary metric (Table~\ref{tab:pa}): A1 $-$ A0 is
\paDataRepExt{} \ci{\paDataRepExtLo}{\paDataRepExtHi} on Pairs\textsubscript{all}, positive in \paDataRepSeedsPos{} of 3
seeds (\paDataRepExtSA, \paDataRepExtSB, \paDataRepExtSC), with P \paDataRepP{} \ci{\paDataRepPLo}{\paDataRepPHi}; on the
secondary Pairs\textsubscript{nat} it is \paDataRepPairs{} \ci{\paDataRepPairsLo}{\paDataRepPairsHi}; A1 passes its
pre-registered rule. Six seeds (seeds 3--5 under a written addendum decided after the 3-seed result; App.~\ref{app:gain})
give \paSixExt{} \ci{\paSixExtLo}{\paSixExtHi} on Pairs\textsubscript{all}, positive in \paSixSeedsPos{} of 6 (seed level
\ci{\paSixExtTLo}{\paSixExtTHi}). Old and new skills stay inside the pre-registered margins (R \paDataRepR{}
\ci{\paDataRepRLo}{\paDataRepRHi}, G \paDataRepG{} \ci{\paDataRepGLo}{\paDataRepGHi}),
and the model relies more on the audio: the real-vs-silent accuracy gap on the cue items grows by \paDataRepGGsil{}
\ci{\paDataRepGGsilLo}{\paDataRepGGsilHi} points (3 seeds). The improvement is on what-is-meant pairs (\paDataRepSsr{}
\ci{\paDataRepSsrLo}{\paDataRepSsrHi}); which-word pairs start near ceiling (\paBaseSsd\,\%; Fig.~\ref{fig:pa}). A set loss
on the same rows adds nothing over cross-entropy (A2 $-$ A1 \paLossDataExt{} \ci{\paLossDataExtLo}{\paLossDataExtHi}):
the improvement comes from the data, not the loss.

\begin{table*}[t]
\caption{Benchmark comparison by primitive. \textbf{JEV~(37)}: our JEV model, the starting point of AF-JEV;
\textbf{AF-JEV~(53)}: the 11 configurations routed to no adapter give the same values as JEV~(37). Bold denotes the best reported point estimate in each row, including external references. Ties are determined at the displayed precision. For license reasons, some benchmarks reported for Qwen-Audio-Jev are not included in this comparison (App.~\ref{app:tasks}). Other markers and notes: App.~\ref{app:t3notes}.}
\label{tab:bench}
\centering\footnotesize
\setlength{\tabcolsep}{3pt}
\resizebox{\textwidth}{!}{
\begin{tabular}{@{}llrrrrrrl@{}}
\toprule
task & dataset & $n$ & JEV~(37) & AF-JEV~(53) & AudioJev & Qwen-Audio-Jev & Optio-Audio-Jev & published best (external) \\
\midrule
\tabBenchRows
\bottomrule
\end{tabular}}
\end{table*}
\textbf{Attribution.} \ifnum\afAvailable=1 The single-version control A4 gives A1 $-$ A4 \afContrastExt{} \ci{\afContrastExtLo}{\afContrastExtHi}
and A4 $-$ A0 \afPackageExt{} \ci{\afPackageExtLo}{\afPackageExtHi} on Pairs\textsubscript{all} (Table~\ref{tab:pa}).\ifnum\afShown=0{}
AF-JEV has no detectable advantage over A4, which reaches \afPackageShare\,\% of its improvement (from unrounded deltas) with about three times the item
repetition, so pairing and exposure are mixed.\fi{} A5 (registered after the A4 result) keeps A1's rows with each set's neutral audio: A1 $-$ A5 is \aFiveExt{}
\ci{\aFiveExtLo}{\aFiveExtHi} (\aFiveSeedsPos{} of 3 seeds positive), A5 $-$ A0 \aFivePkgExt{}
\ci{\aFivePkgExtLo}{\aFivePkgExtHi}:\ifnum\aFiveShown=1{} the pre-registered test is met, so the improvement needs answers fixed
by the emphasis\else{} the registered test falls just short\fi{} (App.~\ref{app:gain}).
A label control (A7), the same contrast audio with one gold for all versions of a sentence, is not distinguished from
matched replay (A7 $-$ A0 \aSevenVsAzero{} \ci{\aSevenVsAzeroLo}{\aSevenVsAzeroHi}) and falls below AF-JEV (A1 $-$ A7
\aSevenVsAone{} \ci{\aSevenVsAoneLo}{\aSevenVsAoneHi}, \aSevenSeedsPos{} of 3 seeds): the improvement comes from labels that
follow the emphasis, not from hearing several versions.\else A pre-registered single-version control (A4) is not yet available, so we attribute the improvement to the
data recipe as a whole.\fi

\ifnum\qrAvailable=1 \textbf{Generality.} On a public backbone (Qwen2-Audio~\cite{chu2024qwen2audio}, 3 seeds; a
separate pre-registration with the same rule; both arms start from the public model after a stage of old-skill
training, which is the reference), PCR meets every pre-registered criterion: A1 $-$ A0 is \qrExt{}
\ci{\qrExtLo}{\qrExtHi} on Pairs\textsubscript{all} (seed level \ci{\qrExtTLo}{\qrExtTHi}), \qrPairs{}
\ci{\qrPairsLo}{\qrPairsHi} on Pairs\textsubscript{nat}, and \qrP{} \ci{\qrPLo}{\qrPHi} on P, with R \qrR{} and G
\qrG. Qwen3-Omni, which starts near ceiling, meets the rule in a follow-up with another option pool (App.~\ref{app:gain}).\fi

\textbf{Stability.} On Qwen2-Audio (pre-registered, 6 seeds, App.~\ref{app:stage}), adding its 13 new tasks in stages or all
at once moves neither Pairs\textsubscript{all} (\jSqExt{} \ci{\jSqExtLo}{\jSqExtHi}) nor the cue-item real-vs-silent gap
(\jSqGG{} \ci{\jSqGGLo}{\jSqGGHi}) detectably.

\textbf{Effectiveness.} No objective added to replay shows a detectable improvement over its matched reference
(Fig.~\ref{fig:forest}, App.~\ref{app:obj}): a cue-directional margin on natural same-text pairs, anchoring
the response to masking the cue span, random masked views, a looped re-reading adapter, and the set loss. All change the training objective; PCR instead changes the replay data,
replacing its synthetic stress items with new labelled stress data.

\textbf{Robustness.} Halving or doubling replay's share (descriptive addendum, decided after the main result) leaves AF-JEV's improvement over the
base almost unchanged (App.~\ref{app:budget}).

\subsection{Comparison with audio JEV models}
\label{sec:bench}
Table~\ref{tab:bench} lists every configuration that we and at least one other system report. AudioJev is run by us
on the same lists through its own interface; Qwen-Audio-Jev's and Optio-Audio-Jev's numbers are published, not
reproduced; training tasks and data differ across systems. JEV~(37) outperforms AudioJev on all 14 directly comparable
configurations (by wide margins on closed-set sound classification, deepfake detection, and quality scoring), Qwen-Audio-Jev
on all 14, including all six Score configurations and speaker verification, and Optio-Audio-Jev on all six. After extension
to 53 skills, AF-JEV retains this advantage: across directly comparable configurations, AF-JEV outperforms AudioJev on \chg{14
of 14}, Qwen-Audio-Jev on \chg{14 of 14}, and Optio-Audio-Jev on \chg{six of six}. These comparisons are based on reported point
estimates rather than statistical tests of cross-system differences.
Relative to JEV~(37), AF-JEV remains within 0.5 percentage points on \chg{four of the five} non-gender Choice configurations,
with a larger decrease on \chg{CochlScene (1.1 points)}. AF-JEV preserves the reported results of all 11 configurations routed
to no residual adapter, covering gender classification, speaker verification, deepfake detection, and quality scoring.
On MMAU we read every AF-JEV checkpoint once after all decisions were frozen: A1 $-$ A0 lies between \trMin{} and
\trMax{} points on every backbone.

\subsection{Comparison with published state of the art}
\label{sec:sota}
Among the 10 configurations with an external published-best reference in Table~\ref{tab:bench}, JEV~(37) achieves better
reported point estimates on six, and AF-JEV also on \chg{six}. Both models improve upon the published references listed in
Table~\ref{tab:bench} on CochlScene (same official test set; all systems train on its training split) and In-the-Wild
(same evaluation set; training data differ, and a closed commercial system reports a lower EER~\cite{xiao2026verispoof}),
achieving up to 83.1\,\% accuracy and 0.76\,\% EER, respectively. Both JEV~(37) and AF-JEV outperform the published
Optio-Audio-Jev results on \chg{all six} directly comparable configurations. On the official Score protocols
(App.~\ref{app:score}), JEV~(37) achieves BVCC utterance- and system-level SRCCs of \scBvccUttSrcc{} and \scBvccSysSrcc,
respectively, closely approaching the corresponding VoiceMOS 2022 best results of \scBvccPubUttSrcc{} and
\scBvccPubSysSrcc. On NISQA, JEV~(37) exceeds the published NISQA v2 correlations in 10 of the 15 test-set-by-dimension
cells, matches three, and trails on loudness prediction in two.

\section{Conclusion}
We proposed PCR, a replay strategy that keeps an adapted JEV model listening, and AF-JEV, the JEV model trained with it. Its key element is how the replay compute budget is
spent: swapping a small share of already-seen synthetic stress items for verified, cue-determined stress-meaning items
improves same-text stress pairs over matched replay with old and new skills inside the pre-registered margins, whereas five
other objectives did not. The JEV model it starts from
gives fast Choice, Noul, and Score decisions. After extending JEV from 37 to 53 tasks, AF-JEV matches or exceeds the
reported performance of the three compared audio JEV systems on every directly comparable configuration. Evaluation of adapted speech models should include cue use
and same-text pairs, not only mean accuracy. Future work: on-device backbones and streaming decisions.

\section*{Limitations}
\textbf{Scope.} The diagnosis and the objective comparisons come from one JEV model built on Muse Spark Open; PCR
is replicated on Qwen2-Audio; on Qwen3-Omni, which starts near ceiling, the registered run falls short and a follow-up with
another option pool meets the rule (App.~\ref{app:gain}). All results
are in a multiple-choice setting with stress and prominence as the cues, and null results are not equivalence results.

\textbf{Data.} The emphasis is signal-processed rather than natural, and \chg{the interpretations are model-written}; neither
was checked by human listeners or annotators. The benchmark comparison is between systems whose training tasks and data
differ (Table~\ref{tab:bench}).

\textbf{Reproducibility.} Every experiment has a written plan, and every confirmatory test a pre-registered decision rule.
The adapter configuration, schedules, and all objective definitions are given in Sec.~\ref{sec:method} and
Apps.~\ref{app:training}--\ref{app:main}.

\section*{Ethics Statement}
The model never identifies any person; speaker representations are computed only transiently inside the forward
pass and are never stored.
The speech comes from public or licensed research corpora, some of it collected from broadcast or online media
(VoxCeleb, In-the-Wild, MELD, podcasts) rather than recorded for research, and the tasks are aggregate benchmark tasks, not profiling of individuals. Some
tasks predict speaker gender, accent, English variety, or emotion from speech; they are trained and evaluated on research
corpora as aggregate benchmark tasks, and such predictors should not be used to profile individuals. The
contrast data modify the prosody of existing LibriSpeech (CC-BY-4.0) recordings; they create no new voices and are
used for training only. We release no model weights, datasets, or synthetic audio with this paper.

\textbf{Use of AI assistants.}
The authors designed the study and wrote and revised the paper. AI assistants were
used to help draft and polish the text and to write and run analysis and training code; all claims, numbers, and code
outputs were checked by the authors.

\bibliography{refs}

\appendix
\section*{Appendix}

\section{The 53 Tasks of AF-JEV and the 44 Used in Skill Addition}
\label{app:tasks}
Table~\ref{tab:tasks} lists the datasets used in skill addition and in AF-JEV (some unnamed), except the stress-contrast sets (Sec.~\ref{sec:method}).
The 28 old tasks (28 of the 37 tasks of JEV~(37); the other nine are routed to no adapter) are the replay data and
(but for the two emotion tasks) the items on which retention (R) is measured; the 16 new tasks are added through the routed adapters. Most are public corpora, among them three SLUE tasks (named entities, spoken QA, speech
acts)~\cite{shon2022slue,shon2023slue2}, several under non-commercial or research-only terms; a few emotion corpora are used
under academic license agreements,
and one music-theory set is synthesised. All data are used for non-commercial research only, and we redistribute none. Some datasets were not used for license reasons.
We use the MSP-Podcast corpus (release 1.12)~\cite{lotfian2019building,busso2026msppodcast}, provided by the
Multimodal Signal Processing Laboratory, The University of Texas at Dallas; its
development was supported by the U.S. National Science Foundation (CNS-2016719). We use the Emotional Speech Dataset
(ESD)~\cite{zhou2021seen,zhou2022emotional}, released by the National University of Singapore and the Singapore
University of Technology and Design for research purposes only.

\begin{table*}[t]
\caption{The 44 tasks (task--dataset pairs) of skill addition and AF-JEV: 16 new tasks added through adapters and 28 old tasks (R on all but the two emotion tasks;
the replay data; PCR replaces TinyStress-15K's share with the stress-contrast sets). Cat.: adapter category (sem semantic and
linguistic, snd sound and music, para paralinguistic). All are multiple choice except two yes/no tasks.
The pronunciation-assessment corpus is not named; the music-theory set is synthesised by us.}
\label{tab:tasks}
\centering\scriptsize
\setlength{\tabcolsep}{3pt}
\begin{tabular}[t]{@{}llc@{}}
\toprule
task & data & cat. \\
\midrule
\multicolumn{3}{@{}l}{\textit{New tasks (16)}} \\
emotion & CMU-MOSEI & para \\
emotion & EmoV-DB & para \\
emotion & IEMOCAP & para \\
emotion & JL-Corpus & para \\
emotion & MEAD & para \\
emotion & MSP-Podcast~\cite{lotfian2019building} & para \\
accent & EdAcc & para \\
accent & VCTK & para \\
English variety & SD-QA & para \\
impression in conversation & licensed conversations & para \\
mispronounced word & L2-ARCTIC & sem \\
named entity & SLUE-VoxPopuli & sem \\
spoken question answering & SLUE-SQA-5 & sem \\
musical key, tempo & industry-standard music data & snd \\
genre, instruments & industry-standard music data & snd \\
chord, interval, function & synthetic (ours) & snd \\
\midrule
\multicolumn{3}{@{}l}{\textit{Old tasks (28)}} \\
emotion & ESD~\cite{zhou2021seen} & para \\
emotion & MELD & para \\
pronunciation, fluency, prosody & pronunciation-assessment data (not named) & sem \\
prominent word, phrase break & Helsinki Prosody & sem \\
\bottomrule
\end{tabular}\hfill
\begin{tabular}[t]{@{}llc@{}}
\toprule
task & data & cat. \\
\midrule
stressed word, stress meaning & Stress-17K & sem \\
emphasised word & TinyStress-15K & sem \\
pace, duration, word count & LibriTTS-R & sem \\
syllables, pauses, contours, counts & LibriSpeech & sem \\
transcript, next utterance & AMI & sem \\
dialogue act & AMI & sem \\
dialogue act & ICSI MRDA & sem \\
speech act, call reason & SLUE-HVB & sem \\
domain, intent, slot & STOP & sem \\
banking intent & MINDS-14 & sem \\
spoken question answering & HeySQuAD & sem \\
spoken translation & FLEURS & sem \\
code-switched transcript & ASCEND & sem \\
sarcasm (yes/no) & MUStARD++ & sem \\
multi-speaker questions & Audio-Reasoner CoTA & sem \\
audio questions & Audio-Reasoner CoTA & snd \\
audio questions & AudioSkills-XL & snd \\
audio questions & AVQA & snd \\
music questions & industry-standard music data & snd \\
audio questions (yes/no) & Clotho-AQA & snd \\
acoustic scene & CochlScene & snd \\
non-speech sound & NonSpeech7k & snd \\
vocal sound & VocalSound & snd \\
instrument family & industry-standard music data & snd \\
\bottomrule
\end{tabular}
\end{table*}

\begin{table*}[!t]
\centering\small
\caption{Objectives added to replay, each vs.\ its matched reference (points, 95\,\%
intervals). Seeds: 2 (margin, natural vs.\ random partner, masked views, loop; loop per seed) or 3 (anchoring, set loss). Pairs\textsubscript{nat}
where measured. P: mean change over the five prosodic-cue units; Pairs\textsubscript{nat}: share of the \paNnat{} natural-speech
same-text sets with every version answered correctly; R: retention, the change in old-task dev accuracy.}
\label{tab:nulls}
\setlength{\tabcolsep}{5pt}
\begin{tabular}{@{}llccc@{}}
\toprule
objective & reference & P & Pairs\textsubscript{nat} & R \\
\midrule
cue margin, natural pairs & replay & \rcDiffP{} \ci{\rcDiffPLo}{\rcDiffPHi} & -- & \rcDiffR{} \ci{\rcDiffRLo}{\rcDiffRHi} \\
\quad natural vs.\ random partner & random partner & \rcNatVsRandomP{} \ci{\rcNatVsRandomPLo}{\rcNatVsRandomPHi} & -- & \rcNatVsRandomR{} \ci{\rcNatVsRandomRLo}{\rcNatVsRandomRHi} \\
cue-span anchoring & non-cue span & \lcLocP{} \ci{\lcLocPLo}{\lcLocPHi} & -- & \lcLocR{} \ci{\lcLocRLo}{\lcLocRHi} \\
1 random masked view & matched replay & \mvOneP{} \ci{\mvOnePLo}{\mvOnePHi} & \mvOnePairs{} \ci{\mvOnePairsLo}{\mvOnePairsHi} & \mvOneR{} \ci{\mvOneRLo}{\mvOneRHi} \\
4 random masked views & matched replay & \mvFourP{} \ci{\mvFourPLo}{\mvFourPHi} & \mvFourPairs{} \ci{\mvFourPairsLo}{\mvFourPairsHi} & \mvFourR{} \ci{\mvFourRLo}{\mvFourRHi} \\
looped re-reading, seed 0 & param.-matched & \lpPSA{} \ci{\lpPSALo}{\lpPSAHi} & \lpPairsSA{} \ci{\lpPairsSALo}{\lpPairsSAHi} & \lpRSA{} \ci{\lpRSALo}{\lpRSAHi} \\
looped re-reading, seed 1 & param.-matched & \lpPSB{} \ci{\lpPSBLo}{\lpPSBHi} & \lpPairsSB{} \ci{\lpPairsSBLo}{\lpPairsSBHi} & \lpRSB{} \ci{\lpRSBLo}{\lpRSBHi} \\
set loss (A2) & CE, same data (A1) & \paLossDataP{} \ci{\paLossDataPLo}{\paLossDataPHi} & \paLossDataPairs{} \ci{\paLossDataPairsLo}{\paLossDataPairsHi} & \paLossDataR{} \ci{\paLossDataRLo}{\paLossDataRHi} \\
\midrule
AF-JEV (A1) & matched replay (A0) & \paDataRepP{} \ci{\paDataRepPLo}{\paDataRepPHi} & \paDataRepPairs{} \ci{\paDataRepPairsLo}{\paDataRepPairsHi} & \paDataRepR{} \ci{\paDataRepRLo}{\paDataRepRHi} \\
\bottomrule
\end{tabular}
\end{table*}

\begin{table}[!tb]
\caption{Single read of every remedy checkpoint on MMAU test-mini after all decisions were frozen
(descriptive). Accuracy in \%; arms are 3-seed means; differences are seed-mean deltas with 95\,\% bootstrap
intervals (items and seeds resampled, seed-paired). Qwen rows: letter-logit protocol, not comparable with published numbers; Muse rows: letter-logit readout, unlike the Choice-head results in Table~\ref{tab:bench}, so their absolute values differ from it. JEV~(37)
and the released models were read in development.}
\label{tab:testread}
\centering\footnotesize
\begin{tabular}{lc}
\toprule
 & MMAU test-mini \\
\midrule
\tabTestReadRows
\bottomrule
\end{tabular}
\end{table}

\section{Training Details}
\label{app:training}
\textbf{JEV~(37).} The released Muse Spark Open weights are frozen. One shared rank-64 low-rank adapter on the query,
key, value and output projections of every decoder layer, an audio bridge, and three linear heads (Choice, Noul, Score)
are trained and stored apart, so removing them restores the released model. A fifth, pre-registered version that added
\jevNfive{} of the 16 new tasks (all but the genre/instrument and music-theory tasks) to the shared adapter was not
adopted. Before adaptation, frozen linear probes on the backbone's layer-40 audio states reach \prGender\,\% (gender) and
\prEmo\,\% (emotion); text-only controls reach at most \prGenderTxt\ and \prEmoTxt\,\%.

\textbf{Skill addition and AF-JEV.} Three rank-8 residual branches, one per task category, are added to the frozen JEV
model; a fixed gate routes each row by its task to one branch or to none, and $B$ starts at zero, so every run starts at
the JEV model (learning rate $10^{-4}$, 64 rows per step; 3{,}000 steps without replay, 4{,}500 for AF-JEV and the
objectives).

\textbf{Compute.} All runs here, including evaluations and smoke tests, used about \cmpGPUh{}
GPU-hours (Muse-based \cmpGPUhIn, Qwen2-Audio \cmpGPUhQa, Qwen3-Omni \cmpGPUhQo).

\textbf{Public backbones.} Qwen2-Audio-7B-Instruct and Qwen3-Omni-30B-A3B-Instruct start from a merged first-stage
adapter and train the routed branches on the 13 new and 20 old tasks licensed for them;
answers: first-token letter logits.

\section{Further Details of the Main Experiments}
\label{app:main}

\subsection{Statistics}
\label{app:stats}
\textbf{Runs.} The arms of PCR vs.\ matched replay (A0--A5) start from the same checkpoint and train for 4{,}500 steps; skill addition without replay trains for 3{,}000 (App.~\ref{app:training}).
Seeds per arm: 3 for A0--A5 and A7 on our model, for the Qwen2-Audio and Qwen3-Omni replications, \chg{the option-writer swap} and the replay-share ablation; A0 and A1 on our model have three more (seeds 3--5) under a written addendum decided after the 3-seed result, and the declared extra read averages these six A1 seeds; 2 for skill addition (Table~\ref{tab:erosion}); 2 or 3 for the objectives (App.~\ref{app:obj}); 6 for staged vs.\ joint addition (App.~\ref{app:stage}); other appendix analyses state theirs. The pass rule of Sec.~\ref{sec:abl} (every arm and backbone) and A5's rule also require the contrast to be positive in at least 2 of the 3 seeds. Intervals are over items (or pair sets) $\times$ seeds; AF-JEV's headline contrasts also get a seed-level Student-$t$ interval (`seed level').
Bootstrap intervals (e.g.\ Tables~\ref{tab:nulls}, \ref{tab:testread}) resample items (or pair sets) and seeds jointly,
10{,}000 times; R's pre-registered noise floor in the diagnosis is $\delta=\deltaR$. Resampling source sentences instead
changes no 95\,\% interval of A1$-$A0 by more than \chg{0.4} points, and its 90\,\% intervals clear the guards
(R $-1.0$, G $-2.0$; post hoc) in every replicate.

\subsection{Stress-contrast data: statistics and an example}
\label{app:scdata}
\textbf{Data.} Utterances come from LibriSpeech train-clean-360 with public forced alignments (CC-BY-4.0), excluding
every evaluation speaker and sentence. Each utterance is analysed once with the WORLD vocoder and resynthesised in a neutral
version and in versions that each raise one candidate word; a version is kept only if an independent re-analysis ranks
its target first. \chg{What-is-meant options are written by Qwen3-Omni-30B-A3B-Instruct~\cite{xu2025qwen3omni} and filtered.}
The block has \dsSsdTrain{} which-word and \dsSsrTrain{} what-is-meant items from \dsSpkTrain{} speakers.
\textbf{Checks.} \chg{Pooled with an earlier same-prompt sample of 50}, \daPoolBad{} of \chg{100} audited sets have a faulty option.
A single-version control (Sec.~\ref{sec:abl}) gets most of the improvement, and a label control (A7) shows that it
depends on labels that follow the emphasis, not on hearing several versions.

\begin{figure}[!htbp]
\centering\small
\fbox{\parbox{0.95\columnwidth}{\raggedright
\textbf{Sentence:} ``as on the day of the funeral the flowers were withered'' (one LibriSpeech utterance, resynthesised)\\[2pt]
\textbf{Version 1:} emphasis on \emph{funeral}. \textbf{Version 2:} emphasis on \emph{flowers}.\\[2pt]
\textbf{Which word is stressed?} (a) funeral (b) flowers \quad gold: (a) for version 1, (b) for version 2\\[2pt]
\textbf{What is meant?} \chg{(a) The flowers were withered on the day of this funeral, not on another event. (b) It was the
flowers that were withered, not the decorations or the guests.} \quad gold: (a) for version 1, (b) for version 2}}
\caption{A stress-contrast set from the training data: the same options for every version, opposite golds. A model can
fit the set only by distinguishing the audio versions.}
\label{fig:example}
\end{figure}

\subsection{Why contrast sets reward listening}
\label{app:theory}
\textbf{Setting.} A contrast set has one recording, analysed once, and $m\ge2$ versions $x_1,\dots,x_m$ resynthesised
from that analysis, each with a different word raised; their gold answers $c_1,\dots,c_m$ are distinct members of one
candidate list. A training row draws a version $J$ (uniformly,
since sets are sampled whole) and, independently of $J$, a prompt $Q$: a question wording from a paraphrase pool and a
random option order $\pi_Q$. The gold position is $Y=\pi_Q(c_J)$. A model gives $p_\theta(\cdot\mid x,q)$ over the
positions with logits $z(x,q)=b(q)+d(x,q)$ as in Eq.~\eqref{eq:split}. It is \emph{emphasis-blind} on the set if
$p_\theta(\cdot\mid x_j,q)$ does not depend on $j$ for any $q$, e.g.\ if it reads only what the versions share
(words, speaker, channel, vocoder), or ignores the audio ($d\equiv0$). Let
$L(\theta)=\mathbb{E}_{J,Q}[-\log p_\theta(Y\mid x_J,Q)]$, the set's term in Eq.~\eqref{eq:obj}.

\begin{proposition}\label{prop:floor}
(a) If $\theta$ is emphasis-blind on the set, $L(\theta)\ge\log m$, with equality iff $p_\theta$ puts $1/m$ on each
gold position for every $q$.
(b) For every $\theta$ and every function $\bar d(q)$, with $\mathrm{osc}(v)=\max_k v_k-\min_k v_k$ over the valid
options,
\[L(\theta)\ge\log m-\mathbb{E}\,\mathrm{osc}\bigl(d(x_J,Q)-\bar d(Q)\bigr).\]
(c) For a fixed prompt $q$ and an emphasis-blind $\theta_0$ with $p_{\theta_0}=\bar e:=\frac1m\sum_j e_{y_j}$, where
$y_j=\pi_q(c_j)$ and $J_j=\partial z(x_j,q)/\partial\theta$,
\[\nabla_\theta L(\theta_0)=\tfrac1m\textstyle\sum_j(J_j-\bar J)^{\top}(\bar e-e_{y_j}),\]
with $\bar J=\frac1m\sum_j J_j$.
\end{proposition}
So $b$ does not enter the bound: lowering the set loss by $\varepsilon$ below $\log m$ needs audio effects that differ
between versions by at least $\varepsilon$ in mean oscillation, and at the best emphasis-blind point the set's gradient
reaches only parameters whose effect on the logits differs between versions.

\emph{Proof.} (a) Given $Q=q$ the output $p$ is the same for every version, and $Y=\pi_q(c_J)$ with $J$ independent of
$Q$. By Gibbs' inequality $\mathbb{E}[-\log p(Y)\mid Q=q]\ge H(Y\mid Q=q)=H(c_J)=\log m$, because $\pi_q$ is a
bijection and the $m$ golds are distinct and equally likely; equality holds iff $p$ is the law of $Y$ given $q$.
Average over $Q$. (b) For logits $u,v$ and any option $k$,
$\log\mathrm{softmax}(u{+}v)_k-\log\mathrm{softmax}(u)_k=v_k-[\mathrm{lse}(u{+}v)-\mathrm{lse}(u)]$ and
$\mathrm{lse}(u{+}v)-\mathrm{lse}(u)\in[\min v,\max v]$, so
$-\log\mathrm{softmax}(u{+}v)_k\ge-\log\mathrm{softmax}(u)_k-\mathrm{osc}(v)$. Take $u=b(Q)+\bar d(Q)$ and
$v=d(x_J,Q)-\bar d(Q)$, so $u+v=z(x_J,Q)$; $\mathrm{softmax}(u)$ depends on $Q$ only, hence is emphasis-blind, and (a)
bounds its expected loss by $\log m$ from below. (c) $\partial L/\partial z(x_j,q)=\frac1m(p_j-e_{y_j})$, and at
$p_j=\bar e$ these terms sum to zero. By the chain rule $\nabla_\theta L=\frac1m\sum_jJ_j^{\top}(\bar e-e_{y_j})$;
subtracting $\bar J^{\top}\frac1m\sum_j(\bar e-e_{y_j})=0$ gives (c).\hfill$\square$

\textbf{Remarks.} Emphasis-free features, even memorised sentences, are shared by all versions of a contrast set, so
the floor $\log m$ (1.13 nats per row on average) binds them.
The condition is necessary, not sufficient: it does not show that training finds an emphasis-dependent solution or
that it transfers to natural speech (Pairs\textsubscript{nat}, P).

\subsection{Replay}
\begin{figure}[!tb]
\centering
\includegraphics{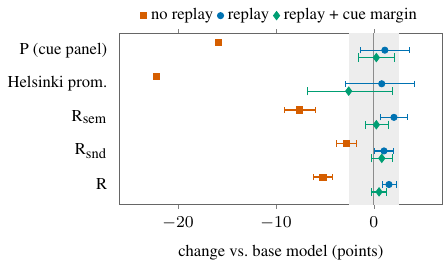}
\caption{Replay reduces the gap: with old-skill replay (per-category adapters) there is no detectable cue-panel
change, and a cue margin adds nothing detectable. No-replay P and prominence are point estimates; other bars are
95\,\% intervals. Replay runs differ in length and mix.}
\label{fig:replay}
\end{figure}

Figure~\ref{fig:replay} gives the replay result of Section~\ref{sec:diag}.

\subsection{Replay share}
\label{app:budget}
Table~\ref{tab:budget} follows a descriptive addendum fixed before its runs (288,000 rows per run, replay share 1/6,
1/3 or 2/3, 3 seeds): AF-JEV's improvement over the base is about the same at every share, and A1 $-$ A0 is positive in
all \budSeedsPosAll{} seed pairs.

\begin{table}[!tb]
\centering\small
\caption{Replay-share ablation (points vs.\ the base, 3 seeds; A1 $-$ A0 with 95\,\% interval). Share: replay's part of
the fixed 288,000-row compute budget.}
\label{tab:budget}
\setlength{\tabcolsep}{3pt}
\resizebox{\columnwidth}{!}{
\begin{tabular}{@{}lccccccc@{}}
\toprule
 & \multicolumn{3}{c}{Pairs\textsubscript{all}} & \multicolumn{2}{c}{R} & \multicolumn{2}{c}{G} \\
\cmidrule(lr){2-4}\cmidrule(lr){5-6}\cmidrule(lr){7-8}
replay (share) & A0 & A1 & A1 $-$ A0 & A0 & A1 & A0 & A1 \\
\midrule
\tabBudgetRows
\bottomrule
\end{tabular}}
\end{table}

\subsection{Augmented options}
\label{app:optio}
Optio-Audio-Jev~\cite{burdisso2026optio} trains with augmented Choice options (extra distractor labels, reworded
options). We ported both into the AF-JEV adapter stage (six fixed-label Choice tasks, heads frozen; not a replication)
as A1X and A0X (3 seeds), against the six-seed A1 and A0. Pre-registered rule: adopt only if the mean dev accuracy over
NonSpeech7k, Clotho-AQA (yes/no) and MELD rises (Welch 95\,\%) with all guards met. A1X $-$ A1 is \oaDevThree{}
\ci{\oaDevThreeLo}{\oaDevThreeHi} points,\ifnum\oaAdopt=1{} so the change is adopted and the test sets are read once.\else{}
so the change is not adopted and no test set was read.\fi{} No other endpoint changes detectably (the listening guards
are too wide to show non-inferiority at $-2$).

\textbf{Robustness probes} (pre-registered, one dev read per checkpoint): clip-true options that do not answer the
question are inserted into \rbNmeld{} MELD questions (OFFQ), and options are reworded on four configurations (REWORD).
OFFQ changes MELD accuracy by \rbJevOffq{} \ci{\rbJevOffqLo}{\rbJevOffqHi} points for JEV~(37) and \rbAoneOffq{}
\ci{\rbAoneOffqLo}{\rbAoneOffqHi} for AF-JEV. Augmentation removes the drop (A1X $-$ A1 \rbDOffq{}
\ci{\rbDOffqLo}{\rbDOffqHi}) and changes fewer answers under REWORD (\rbDChg{} \ci{\rbDChgLo}{\rbDChgHi}); listening data
changes neither (A1 $-$ A0: \rbAAOffq{} \ci{\rbAAOffqLo}{\rbAAOffqHi}; \rbAAChg{} \ci{\rbAAChgLo}{\rbAAChgHi}; 98.75\,\% intervals for these four primary tests). The registered batch-identity control failed because batch composition alone changes
\rbFloorFlips{} of \rbFloorN{} answers on JEV~(37), so the reads were scored under an addendum written before any probe
result was seen.

\subsection{The graft}
\label{app:graft}
\begin{figure}[!tb]
\centering
\includegraphics{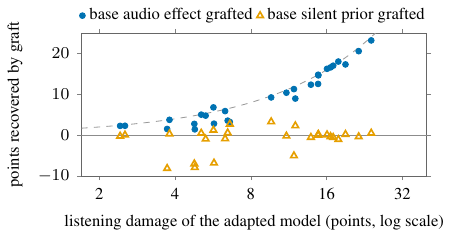}
\caption{Listening damage is in the audio effect. Each point is an old-skill unit with $\ge$\,2 points of listening damage without replay
(mean over 3 adapter designs $\times$ 2 seeds); the dashed line is full recovery. Grafting the base audio effect
(blue) recovers most of each unit's damage, whatever its size; the base silent prior (orange) recovers about none or
makes it worse.}
\label{fig:graft}
\end{figure}

Figure~\ref{fig:graft} shows the graft unit by unit. The \grNall{} units are the question types of \grNtab{} old tasks of Table~\ref{tab:tasks}
and of StressTest and StressPresso, each on a dev or dev-proxy list or both; over the \grN{} units with $\ge$\,2
points of damage, the audio-effect graft recovers a median \grMedPct\,\% of it, the prior graft
\grPriorMedPct\,\%.
\textbf{Structural fixes.} Restricting updates to audio-token positions makes old skills fall further (difference
\pmDiffR{} \ci{\pmDiffRLo}{\pmDiffRHi}) and moves answers toward the text prior; a cue subspace fails its feasibility
screen (\rkFoneNN{} of \rkNspaces{} spaces are low-rank) and is not cue-specific (it also captures \rkCtrlNN\,\% of non-cue
masking changes), so it was not trained.

\subsection{The AF-JEV result in detail}
\label{app:gain}
\textbf{Notes to Table~\ref{tab:pa}.} Base-model levels: Pairs\textsubscript{all} \paBaseExt\,\%, which-word sets
\paBaseSsd\,\%, what-is-meant sets \paBaseSsr\,\%. Pairs\textsubscript{all}: \paNsets{} sets (\paNnat{} natural +
\paNsyn{} synthetic); Pairs\textsubscript{nat}: the \paNnat{} natural sets; which / meant: the \paNssd{} which-word and
\paNssr{} what-is-meant sets of Pairs\textsubscript{all}.

\textbf{Decision rule.} The rule's registered guards (pooled point estimates) are R and G vs.\ A0 not
below $-1.0$ and $-2.0$, and R vs.\ the base not below $-\delta$.

\begin{figure}[!tbp]
\centering
\includegraphics{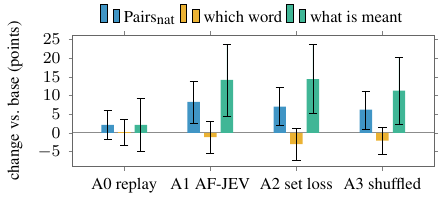}
\caption{Where the improvement lands: change in same-text pair accuracy vs.\ the base model per arm (3 seeds pooled, 95\,\%
intervals). AF-JEV raises what-is-meant pairs well beyond matched replay.}
\label{fig:pa}
\end{figure}

\textbf{Further results.} Over six seeds: Pairs\textsubscript{nat} \paSixPairs{} \ci{\paSixPairsLo}{\paSixPairsHi} (seed
level \ci{\paSixPairsTLo}{\paSixPairsTHi}), P \paSixP{} \ci{\paSixPLo}{\paSixPHi}, R \paSixR{} \ci{\paSixRLo}{\paSixRHi}, G
\paSixG{} \ci{\paSixGLo}{\paSixGHi}. The improvement is on what-is-meant sets (\paDataRepSsr{}
\ci{\paDataRepSsrLo}{\paDataRepSsrHi}, 3 seeds; Table~\ref{tab:pa}); which-word sets start near ceiling (\paBaseSsd\,\% for the base; Fig.~\ref{fig:pa}).
A2 is not better than A1 (\paLossDataExt{} \ci{\paLossDataExtLo}{\paLossDataExtHi}).

\textbf{Neutral-audio control (A5),} registered before its runs: A1's rows, with every clip replaced by its
set's neutral resynthesis. Rule: the improvement needs the emphasis iff pooled A1 $-$ A5 on Pairs\textsubscript{all} has a
95\,\% interval above zero and is positive in at least 2 of 3 seeds. A1 $-$ A5 is \aFiveExt{}
\ci{\aFiveExtLo}{\aFiveExtHi} (\aFiveSeedsPos{} of 3 seeds).\ifnum\aFiveShown=1{} The rule is met.\else{} The lower
end rounds to zero, so the rule is not met (\textsc{not shown}).\fi{} A5 $-$ A0 is \aFivePkgExt{}
\ci{\aFivePkgExtLo}{\aFivePkgExtHi}.

\textbf{Label control (A7):} A1's stress-contrast data, but every version of a sentence gets the same gold, so
the labels no longer follow the audio; it is judged under its registered rule on Pairs\textsubscript{all} (3 seeds).
A1 $-$ A7 is \aSevenVsAone{} \ci{\aSevenVsAoneLo}{\aSevenVsAoneHi} (\aSevenSeedsPos{} of 3 seeds
positive) and A7 $-$ A0 is \aSevenVsAzero{} \ci{\aSevenVsAzeroLo}{\aSevenVsAzeroHi}, with A1 $-$ A0 \paDataRepExt{}
\ci{\paDataRepExtLo}{\paDataRepExtHi} as in Table~\ref{tab:pa}. Verdict: \textsc{label-determined}.

\textbf{Qwen3-Omni replication,} registered before the Qwen2-Audio result was known, with the same rule and setup:
A1 $-$ A0 is \qoExt{} \ci{\qoExtLo}{\qoExtHi} on Pairs\textsubscript{all}, so the interval includes zero (\textsc{not replicated});
Pairs\textsubscript{nat} is \qoPairs{} \ci{\qoPairsLo}{\qoPairsHi}, R \qoR{}, and G \qoG.
Qwen3-Omni is near ceiling on which-word sets (\qoBaseSsd\,\%), which leaves the primary metric little room; on
what-is-meant sets, where it starts at \qoBaseSsr\,\%, A1 $-$ A0 is \qoSsr{} \ci{\qoSsrLo}{\qoSsrHi}.
Qwen3-Omni also wrote and judged those options, but the self-written-options
hypothesis is rejected under its pre-registered rule: untrained, it answers options written by gpt-oss-120b better than
its own (\qxOtherAcc{} vs.\ \qxOwnAcc\,\%; own $-$ other \qxOwnMinusOther{} \ci{\qxOwnMinusOtherLo}{\qxOwnMinusOtherHi},
upper end near zero; same direction on Qwen2-Audio). And it does learn: on the stress-contrast dev split (no
run trained on it; same generation pipeline; same items for both models), A1 $-$ A0 on what-is-meant is
\qxQoSsrDelta{} (A0 \qxQoSsrAzero{} $\to$ A1 \qxQoSsrAone\,\%; above \qxQoSsrSeedMin{} in each of 3 seeds) and on which-word
\qxQoSsdDelta{} (from \qxQoSsdAzero\,\%), closing \qxQoHeadroom\,\% of A0's headroom (Qwen2-Audio:
\qxQaDelta{} from \qxQaAzero\,\%, \qxQaHeadroom\,\%). So Qwen3-Omni misses the registered rule because it
starts near ceiling, not because it fails to learn or wrote the options; the registered result stays \textsc{not replicated}.
\chg{\textbf{Option-writer swap (A1w),} registered after the Qwen3-Omni result and before its generation: A1 with the
what-is-meant options written and judged by gpt-oss-120b (open weights,
Apache-2.0; \citealp{openai2025gptoss}; judge readout fixed after a smoke test), on the \qwPool{} sets kept by both
pipelines, so writer and pool change together. Under the Qwen3-Omni rule, A1w $-$ A0 is \qwExt{} \ci{\qwExtLo}{\qwExtHi}
on Pairs\textsubscript{all}, positive in \qwSeedsPos{} of 3 seeds:\ifnum\qwReplicates=1{} the rule is met
(\textsc{replicates}).\else{} the rule is not met.\fi{} A1w $-$ A1 is \qwVsExt{} \ci{\qwVsExtLo}{\qwVsExtHi},\ifnum\qwDistinct=0{} so
A1w is not distinguished from A1.\else{} so A1w is distinguished from A1.\fi{} As the writer hypothesis is rejected
above, A1w is a replication under another option pool, not evidence about the writer.
}

\subsection{The objectives on top of replay}
\label{app:obj}
\begin{figure}[t]
\centering
\includegraphics{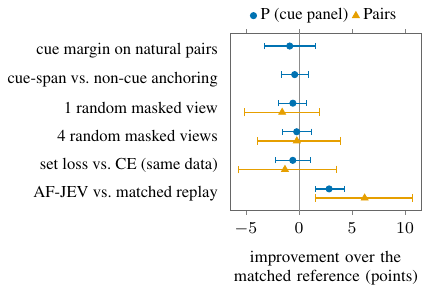}
\caption{Only AF-JEV beats its matched reference. Each row is a pre-registered contrast on top of replay
(reference: replay, non-cue span, matched replay, and CE on the same data; pooled 95\,\% intervals; 2--3 seeds). Pairs is
Pairs\textsubscript{nat} (\mvNsets{} natural sets) where measured.}
\label{fig:forest}
\end{figure}

\textbf{The objectives,} each added to the same replay run's cross-entropy and compared with a run lacking only
that term: a cue margin (hinge on natural same-text pairs; control: random partner), effect anchoring (KL asking the
adapted model to react to masking the cue span as the base does; control: non-cue span), masked views (the same on 1
or 4 random spans), looped re-reading (last four layers re-run three times; control: parameter-matched) and a set loss
(soft maximum of a contrast set's member losses). \textbf{Results.} None beats its reference (Fig.~\ref{fig:forest});
masked views bring no improvement beyond replay.

\subsection{Staged vs.\ joint skill addition}
\label{app:stage}
Pre-registered on Qwen2-Audio with the replication's matched-replay setup (6 seeds): J adds the 13 new tasks (App.~\ref{app:training}) at once,
SQ in three batches with each skill's total rows equal to J's, SN in three equal stages. Rule on SQ $-$ J (new-task
dev accuracy): staged (joint) better if the 95\,\% interval lies above (below) zero, equivalent if the
90\,\% interval lies within $\pm$1 point. SQ $-$ J is \jSqNew{} \ci{\jSqNewLo}{\jSqNewHi},\ifcase\jOutcome{} so joint
training is better (\textsc{joint-better}).\or{} so the order does not matter (\textsc{equivalent}).\or{} so staging is better
(\textsc{staged-better}).\else{} which is inconclusive.\fi{} No listening measure moves detectably (Table~\ref{tab:j44}).

\begin{table}[!tbp]
\centering\scriptsize
\caption{Staged vs.\ joint skill addition on Qwen2-Audio (6 seeds). J: mean level (in-job dev accuracy, \%) or change vs.\ the
reference (R, P, Pairs\textsubscript{all}, prosody gap; points); gap: real minus silent accuracy. Contrasts: mean paired difference with 95\,\% interval
($t$ over seeds for in-job metrics, bootstrap otherwise).}
\label{tab:j44}
\setlength{\tabcolsep}{2pt}
\begin{tabular}{@{}lrrr@{}}
\toprule
 & J & SQ $-$ J & SN $-$ J \\
\midrule
\jTabRows
\bottomrule
\end{tabular}
\end{table}

\begin{table}[!tbp]
\centering\small
\caption{Latency, median (95th percentile) in ms, of single-pass (heads) and generated
answers (8 GB300 GPUs, weights re-gathered per step, KV cache), one request per GPU, $K=4$; ratios over the heads median.}
\label{tab:latency}
\setlength{\tabcolsep}{2pt}
\begin{tabular}{@{}rrrrrr@{}}
\toprule
clip & heads & 2 tokens & ratio & 8 tokens & ratio \\
\midrule
\multicolumn{6}{@{}l}{\emph{JEV (37)}} \\
\latRowJFive
\latRowJTen
\latRowJThirty
\multicolumn{6}{@{}l}{\emph{AF-JEV (53), one routed adapter open}} \\
\latRowAFive
\latRowATen
\latRowAThirty
\bottomrule
\end{tabular}
\end{table}

\section{Additional Results}
\label{app:results}
\begin{table}[!tb]
\centering\small
\caption{Score tasks on the official protocols. Top: BVCC (VoiceMOS 2022 main track), utterance and system level;
\textsuperscript{$\dagger$}our run (AudioJev, UTMOS22~\cite{saeki2022utmos}, SSL-MOS
B01~\cite{cooper2022generalization}); other rows published: VMC22 best~\cite{huang2022voicemos} (utterance level and system MSE from team T17,
system LCC and SRCC from team T11), RAMP~\cite{wang2023ramp}. Bottom: NISQA per-condition Pearson $r$ after first-order mapping, JEV~(37) vs.\ NISQA
v2 as published~\cite{mittag2021nisqa}, compared at the published two decimals. Best (top) or higher (bottom) in bold.}
\label{tab:score}
\setlength{\tabcolsep}{3pt}
\resizebox{\columnwidth}{!}{
\begin{tabular}{@{}lcccccc@{}}
\toprule
 & \multicolumn{3}{c}{utterance} & \multicolumn{3}{c}{system} \\
\cmidrule(lr){2-4}\cmidrule(lr){5-7}
BVCC & MSE$\downarrow$ & LCC & SRCC & MSE$\downarrow$ & LCC & SRCC \\
\midrule
\tabScoreBvccRows
\midrule
 & \multicolumn{2}{c}{FOR} & \multicolumn{2}{c}{P501} & \multicolumn{2}{c}{LIVETALK} \\
\cmidrule(lr){2-3}\cmidrule(lr){4-5}\cmidrule(lr){6-7}
NISQA $r$ & JEV & NISQA & JEV & NISQA & JEV & NISQA \\
\midrule
\tabScoreNisqaRows
\bottomrule
\end{tabular}}
\end{table}
\begin{table}[!tb]
\centering\small
\caption{Best single run per row under Optio-Audio-Jev's protocol: for us the best of $k$ test-read runs, for
Optio-Audio-Jev the best of its \optNcfg{} configurations (superscripts as in Table~\ref{tab:bench}); each is a single
seed selected on the test set, so optimistic by construction. Seed means (Table~\ref{tab:bench})
for reference. Accuracy in \%; Clotho-AQA: EER in \% (lower is better). The better of the two in bold.}
\label{tab:optbest}
\resizebox{\columnwidth}{!}{
\begin{tabular}{@{}lrlrrrr@{}}
\toprule
dataset & ours, best & run & $k$ & Optio, best & JEV~(37) & AF-JEV \\
\midrule
\tabOptBestRows
\bottomrule
\end{tabular}}
\end{table}
\begin{table*}[!tb]
\centering\small
\caption{KL distillation from JEV~(37) (KD, $\lambda=\kdLambda$): differences in points with 95\,\% intervals (dev
accuracy: Welch $t$ over seeds; other endpoints: item and seed bootstrap). A1KD and A0KD: seeds 1--3 (seed 0 selected $\lambda$); A1 and A0: seeds 0--5. The A1 $-$ A0 column repeats
the data result (6 seeds) with this scorer's bootstrap draws.}
\label{tab:kd}
\begin{tabular}{@{}lllll@{}}
\toprule
endpoint & A1KD $-$ A1 & A0KD $-$ A0 & A1KD $-$ A0KD & A1 $-$ A0 \\
\midrule
\kdTabRows
\bottomrule
\end{tabular}
\end{table*}
\subsection{Routing check}
Closing all adapters reproduces JEV~(37)'s logits on all \auN{} dev panel items (same batches), so the
damage can only enter through the adapters.

\subsection{Objectives added to replay}
Table~\ref{tab:nulls} gives the numbers behind Fig.~\ref{fig:forest}, plus the random-partner and looped re-reading rows.

\subsection{Benchmark read}
\label{app:t3notes}
The single post-freeze read (Sec.~\ref{sec:bench}) is Table~\ref{tab:testread}.

\textbf{Notes to Table~\ref{tab:bench}.} In the AF-JEV~(53) column, the speaker-gender, speaker-verification, In-the-Wild, and all Score cells equal
JEV~(37) (their tasks are routed to no adapter); the MMAU cell is the single post-freeze read (A1 seed
mean, read with the Choice head); the other five (CochlScene, NSynth, NonSpeech7k, MELD, Clotho-AQA) come from the declared extra read,
decided after these numbers were known (A1 mean over \xrNseeds{} seeds; descriptive).
\textsuperscript{m} our two-clip mapping for AudioJev (AudioJev has no speaker-verification input; excluded from counts).
Qwen-Audio-Jev: published v3 numbers~\cite{chen2026qwenaudiojev} (its Tables 4, 6, 7; MMAU-mini).
Optio-Audio-Jev~\cite{burdisso2026optio}: single seed, best of \optNcfg{} configurations on two other backbones, 2
Qwen2-Audio (full fine-tuning) or 3 Qwen3-Omni (LoRA); readout O Optio or J its Qwen-Audio-Jev head, stage s SFT, r
+RLCD, a augmented; official test splits, sizes as ours (its code release). n.c.: other split or dataset; (\,): list
version not stated, not counted; Score: other metrics; --: not reported. Published best (external): best number on the same split
and metric (survey to December 2026; self-reports with no stated split not counted); \textsuperscript{q/o} from the
Qwen-Audio-Jev / Optio-Audio-Jev column; for Score rows no published work reports this pooled metric on a stated split
(official protocols: App.~\ref{app:score}). All lists were consulted during development. VoxCeleb1 gender: our list; cl.: cleaned trials; NISQA: pooled test sets.

\subsection{Latency of a single-pass decision}
\label{app:latency}
Table~\ref{tab:latency} gives the latency check cited in the introduction (\latNreq{} timed requests per cell; only
within-job ratios are meaningful): a two-token answer takes \latARatioMin--\latARatioMax{} times as long as the
single-pass decision.

\subsection{Score tasks on the official protocols}
\label{app:score}
Table~\ref{tab:score} gives the Score tasks on the official protocols, under which our runs of the published baselines reproduce their numbers; JEV~(37) is above
NISQA v2 in \scNisqaHigher{} of 15 cells.

\subsection{Calibration stage}
\label{app:rlcd}
RLCD, Optio-Audio-Jev's one-step bandit calibration stage~\cite{burdisso2026optio}, was ported unchanged and run from
each AF-JEV seed (RL; 3 seeds; routed adapters only, so not a replication) with a CE-only control (RC).
Registered rule: RL $-$ A1 lowers dev ECE (95\,\%), all guards met. RL $-$ A1
is \rlEce{} \ci{\rlEceLo}{\rlEceHi} points,\ifcase\rlOutcome{} so RLCD does not improve calibration (it raises ECE; RC $-$ A1 \rcEce{}
\ci{\rcEceLo}{\rcEceHi}).\or{} so RLCD calibrates but fails a guard.\else{} so RLCD lowers ECE (against RC: \rlrcEce{}
\ci{\rlrcEceLo}{\rlrcEceHi}).\fi{} A later committed test read agrees.

\subsection{Best single run per row (Optio-Audio-Jev's protocol)}
\label{app:optbest}
Table~\ref{tab:optbest} applies that column's rule (best single run, selected on the test set) to our test-read runs:
our best run is ahead on \cntObWin{} of \cntObN{} rows (\obWinRows).

\subsection{Distillation from JEV~(37)}
\label{app:kd}
AF-JEV's replayed-benchmark dev accuracy is \kdGapAoneAbs{} points below JEV~(37)'s, so we pre-registered KL distillation
from it on the replay rows ($\lambda=\kdLambda$; seeds 1--3 vs.\ six-seed A1 and A0), adopted if their mean dev
accuracy (four benchmarks) rises (95\,\%) with all guards met.
\ifcase\kdOutcome{} KD raises it by \kdDevb{} \ci{\kdDevbLo}{\kdDevbHi} points with every guard met.\or{} KD raises it
by \kdDevb{} \ci{\kdDevbLo}{\kdDevbHi} points but fails the guard on\ifnum\kdExtPass=0{}
Pairs\textsubscript{all}\fi\ifnum\kdExtPass=0\ifnum\kdGGPass=0{} and on\fi\fi\ifnum\kdGGPass=0{} the real-vs-silent gap\fi{} (point estimates; Table~\ref{tab:kd}).\else{} KD does not detectably raise it (\kdDevb{}
\ci{\kdDevbLo}{\kdDevbHi}).\fi{} No test set was read.

\subsection{Hard-case hints in the prompt}
\label{app:hx}
Pre-registered, eval-only (A1): the dev benchmarks' Choice prompts name A1's three most-confused label
pairs, found on half the dev items; the rest is scored (\hxNodd{} items, \hxSeeds{} seeds). It
helps if the weak rows' mean (MELD, NSynth) rises (98.3\,\%, Bonferroni, 3 arms) and the others lose
under one point (90\,\%). The weak rows' mean does not rise (\hxWeak{} \ci{\hxWeakLo}{\hxWeakHi}; others \hxCtrl{}).

\end{document}